\documentclass{article} 
\usepackage{iclr2027_conference}
\usepackage{times}

\usepackage{amsmath,amsfonts,bm}

\def\eqref#1{equation~\ref{#1}}

\def\1{\bm{1}}

\DeclareMathAlphabet{\mathsfit}{\encodingdefault}{\sfdefault}{m}{sl}
\SetMathAlphabet{\mathsfit}{bold}{\encodingdefault}{\sfdefault}{bx}{n}

\usepackage{hyperref}
\usepackage{url}
\usepackage{amsmath,amssymb}
\usepackage{algorithm}
\usepackage{algpseudocode}
\usepackage{graphicx}
\usepackage{subcaption}
\usepackage{xcolor}
\usepackage{listings}
\usepackage[most]{tcolorbox} 
\usepackage{subcaption}
\usepackage{booktabs}
\usepackage{multirow} 
\usepackage{makecell}
\usepackage{forest}

\forestset{
    scntree/.style={for tree={draw, rounded corners, font=\footnotesize,
                    inner sep=2pt, l sep=6pt, s sep=4pt, edge={thin}}},
    best/.style={fill=black!15, very thick, edge={very thick}},
}
\newcommand{\scnode}[3]{\par\noindent\textbf{#1.}\ \textbf{Description:} #2\par
\noindent\textbf{Plan:} #3\par\medskip}
\definecolor{phcolor}{HTML}{B3261E}      
\definecolor{sharedcol}{HTML}{5F6B7A}    
\definecolor{nlpcol}{HTML}{1F5FA8}       
\definecolor{codecol}{HTML}{2E7D32}      
\definecolor{judgecol}{HTML}{B25E09}     
\definecolor{knowcol}{HTML}{6A3FA0}      

\newcommand{\ph}[1]{\textcolor{phcolor}{\ttfamily\{#1\}}}
\newcommand{\pmsd}[2]{#1{\tiny$\,\pm\,$#2}}

\lstdefinestyle{promptstyle}{
  basicstyle=\ttfamily\scriptsize,
  columns=fullflexible,
  keepspaces=true,
  breaklines=true,
  breakatwhitespace=true,
  breakindent=0pt,
  breakautoindent=true,
  showstringspaces=false,
  escapechar=!,
  upquote=false,
  aboveskip=0pt, belowskip=0pt,
}

\lstdefinestyle{codestyle}{
  language=Python, basicstyle=\ttfamily\tiny, columns=fullflexible, keepspaces=true,
  breaklines=true, showstringspaces=false, upquote=true, frame=single, rulecolor=\color{black!30},
  literate={"}{{\char34}}1,
}

\tcbset{
  promptbase/.style={
    enhanced, breakable, listing only,
    listing options={style=promptstyle},
    colback=#1!4!white, colframe=#1!85!black,
    coltitle=white, fonttitle=\bfseries\small,
    boxrule=0.6pt, arc=2pt, left=5pt, right=5pt, top=4pt, bottom=4pt,
    attach boxed title to top left={xshift=6pt, yshift=-2.2mm},
    boxed title style={colback=#1!85!black, arc=2pt, boxrule=0pt},
    before skip=10pt, after skip=10pt,
  },
}
\newtcblisting{sharedprompt}[1]{promptbase=sharedcol, title={#1}}
\newtcblisting{nlpprompt}[1]{promptbase=nlpcol, title={#1}}
\newtcblisting{codeprompt}[1]{promptbase=codecol, title={#1}}
\newtcblisting{judgeprompt}[1]{promptbase=judgecol, title={#1}}
\newtcblisting{knowprompt}[1]{promptbase=knowcol, title={#1}}

\newcommand{\ours}{\textsc{TACO}}
\newcommand{\vni}{\texttt{abandon}}
\newcommand{\vpa}{\texttt{partial}}
\newcommand{\vfu}{\texttt{full}}
\newcommand{\llm}[1]{\mathrm{LLM}_{\mathrm{#1}}}

\usepackage[most]{tcolorbox}
\usepackage{fvextra}
\usepackage{xcolor}
\usepackage{titletoc}

\title{Think in Language, Act in Code: Searching Programmatic Policies via Natural Language}

\author{%
Hamid Reza Dehbashi\textsuperscript{\normalfont 1,3}
\And
Kiarash Aghakasiri\textsuperscript{\normalfont 1,3}
\And
Elia Piccoli\textsuperscript{\normalfont 2,3}
\And
Michael Johanson\textsuperscript{\normalfont 1}
\And
Levi H.~S.~Lelis\textsuperscript{\normalfont 1,3} \\ \\
\normalfont\textsuperscript{1}Department of Computing Science, University of Alberta\\
\textsuperscript{2}Department of Electrical \& Computer Engineering, University of Alberta\\
\textsuperscript{3}Alberta Machine Intelligence Institute (Amii)
}

\iclrfinalcopy 
\begin{document}

\maketitle

\begin{abstract}
Programmatic policies offer an appealing representation for reinforcement learning because they can translate the general knowledge encoded in foundation models into functions that issue low-level actions in the environment. However, synthesizing effective programs through interaction with an environment is challenging, as the space of possible programs is vast and small syntactic changes can lead to large and often unpredictable changes in behavior. We tackle this challenge by searching in an abstraction of the program space through LLM-proposed natural language programs, using feedback from environment interactions to guide the search. Each natural language program specifies a candidate strategy and is translated into an executable policy through iterative Python code synthesis. This creates a two-level search process in which natural language guides the exploration of strategies while program synthesis grounds these strategies into executable policies. Experiments on a set of MiniHack tasks, Montezuma's Revenge, and MicroRTS show that searching through natural language programs improves both the efficiency of programmatic policy search and the quality of the policies discovered.
\end{abstract}

\section{Introduction}
\label{sec:intro}
Reinforcement learning (RL) has achieved strong performance in challenging sequential decision-making problems, but the resulting policies are often represented by large neural networks that can be difficult to inspect and modify \citep{sutton2018rl,mnih2015human,schulman2017ppo}. Programmatic policies provide a complementary representation: the policy is an executable program that maps observations to actions. Earlier work has synthesized programmatic policies using domain-specific languages, imitation from neural policies, state machines, learned program representations, and direct search \citep{bastani2018viper,verma2018pirl,inala2020synthesizing,trivedi2021leaps,qiu2022programmatic,liu2023hierarchical,abdollahi2023polis}. Such policies expose their control flow explicitly, making them amenable to direct inspection and modification.

Large language models (LLMs) substantially expand the range of programs that can be synthesized by generating executable programs from natural-language specifications \citep{chen2021codex,liang2023codepolicies}. Recent work has used LLMs as proposal mechanisms within iterative optimization loops, generating candidate programs that are evaluated and subsequently improved based on feedback \citep{romeraparedes2024funsearch,liu2024eoh,ma2024eureka,cheng2024trace,ishida2024langprop,novikov2025alphaevolve}. These capabilities suggest an alternative approach to policy discovery: instead of optimizing neural parameters, use an LLM to propose policies, evaluate them through interaction with the environment, and use the resulting feedback to guide subsequent proposals.

The central difficulty is search. The space of Python policies is enormous and non-differentiable, and small changes to a program can produce either negligible or substantial changes in its behavior. Pure score-guided program search may therefore spend substantial computation exploring low-level implementation variations instead of meaningful changes to the underlying policy strategy. Execution-guided refinement provides richer feedback by exposing trajectories and failures to the optimizer \citep{cheng2024trace,kuang2025game,ishida2024langprop}, but repeatedly refining a single program may hinder the exploration of behaviorally distinct policies.

Natural language offers a useful abstraction of this search space. Instead of searching only over executable code, one can represent a policy's intended behavior as a \emph{natural-language policy (NLP)} and organize exploration around changes to that NLP. We call search over such NLPs \emph{semantic search}, in contrast to search over their concrete code realizations. 
Evolution of Heuristics (EoH), for example, co-evolves natural-language ``thoughts'' and executable heuristics \citep{liu2024eoh}, while MLES extends this idea to programmatic control policies and incorporates behavioral evidence into evolutionary policy discovery \citep{hu2026mles}. More broadly, Tree of Thoughts, RAP, and Language Agent Tree Search demonstrate the value of searching over language-level reasoning states rather than committing to one reasoning trajectory \citep{yao2023tot,hao2023rap,zhou2024lats}. 

We argue that efficient semantic search requires more than attaching a natural-language rationale to each executable program. 
First, an NLP should be structured enough to support localized modifications, enabling search in the natural-language space. 
Second, it should be grounded in observed behavior, allowing the search to determine which parts were successfully executed and where execution deviated from the intended behavior. 
Third, a promising NLP should not be discarded simply because its first code realization is defective: the quality of a strategy represented by an NLP and the quality of a particular code realization are distinct. 
Finally, knowledge acquired through experience while exploring one NLP should be reusable when exploring others rather than repeatedly rediscovered.

We introduce \ours{} (\textbf{T}hink in Language, \textbf{A}ct in \textbf{CO}de), a framework for programmatic policy discovery that searches a tree of natural-language policies.
Each NLP includes a description of the candidate policy strategy together with a plan for its intended behavior. 
After a new NLP is proposed, an LLM realizes it as Python code conditioned on the NLP.
The code is executed in the environment, and the resulting transitions are used both to assess whether the code faithfully realizes the NLP and to guide subsequent code refinements.
Instead of assigning the NLP node the score of a single code sample, \ours{} uses \emph{committed code realization}: it keeps the NLP fixed for a bounded number of code-refinement steps while improving its executable realization.
A UCB-style selection rule \citep{auer2002ucb,kocsis2006uct} allocates search effort among NLP nodes, while a shared natural-language knowledge library makes information about environment dynamics, object semantics, and recurring failure modes available across branches.
This design creates two coupled search levels. The outer search explores \emph{what to do} by searching over structured NLPs, while the inner code-realization process determines \emph{how to realize it} as executable code.

Our contributions are:
\textbf{(1)} We formulate programmatic policy discovery as \emph{structured semantic search}, in which natural-language policies are explicit search objects representing intended policy behavior rather than auxiliary explanations attached to code.
\textbf{(2)} We introduce \emph{committed code realization}, in which each NLP receives a bounded code-refinement budget, allowing the strategy to be evaluated through multiple code-refinement steps rather than a single stochastic code realization.
\textbf{(3)} We combine semantic tree search with a shared natural-language knowledge library, allowing execution-derived discoveries to inform the exploration and realization of policies across different branches.
\textbf{(4)} We evaluate \ours{} on a broad collection of MiniHack
tasks~\citep{samvelyan2021minihack}, on Montezuma's Revenge via
OCAtari~\citep{delfosse2023ocatari}, and on MicroRTS~\citep{ontanon2013microrts}, comparing against code-level
optimization and semantic-search baselines and ablating the mechanisms
above.
\section{Problem Definition}
\label{sec:problem}

We consider a Markov decision process (MDP)
$
\mathcal{M}=(\mathcal{S},\mathcal{A},P,R,\gamma),
$
where $\mathcal{S}$ is the state space, $\mathcal{A}$ is the action space,
$P(s_{t+1}\mid s_t,a_t)$ is the transition distribution,
$R(s_t,a_t,s_{t+1})$ is the reward function, and
$\gamma\in[0,1]$ is the discount factor.
At time step $t$, the agent observes $s_t\in\mathcal{S}$, selects $a_t\in\mathcal{A}$, and receives
$r_t=R(s_t,a_t,s_{t+1})$; the environment then transitions to
$s_{t+1}\sim P(\cdot\mid s_t,a_t)$.

Let $\mathcal{L}$ denote a programming language and
${\Pi}_{\mathcal{L}}$ the space of executable policy programs
expressible in $\mathcal{L}$. The language may be a domain-specific
language or a general-purpose language such as Python; in this work, we
use Python. Each program $\pi\in{\Pi}_{\mathcal{L}}$ encoding a policy, when executed
on a state $s_t$, produces an action
$
a_t=\pi(s_t),
$
and therefore induces a deterministic policy from $\mathcal{S}$ to
$\mathcal{A}$.

Executing $\pi$ in a finite-horizon episodic environment induces a
distribution over trajectories
$
\tau=(s_0,a_0,r_0,s_1,a_1,r_1,\ldots,s_T),
$
which we denote by $p(\tau\mid \pi)$. The quality of a program is measured
by its expected discounted return,
$J(\pi)=
\mathbb{E}_{\tau\sim p(\tau\mid \pi)}
\sum_{t=0}^{T-1}\gamma^t r_t
.$
Our goal is to find an executable programmatic policy
$\pi^\star\in\Pi_{\mathcal{L}}$ that maximizes the expected discounted
return:
$
\pi^\star \in
\arg\max_{\pi\in\Pi_{\mathcal{L}}} J(\pi).
$

\section{Structured Semantic Search for Programmatic Policies}
\label{sec:method}
Directly searching ${\Pi}_{\mathcal{L}}$ is difficult because small
syntactic changes to a program can correspond to large behavioral changes,
while programs with substantially different syntax can implement similar
high-level strategies. 
We therefore introduce a semantic policy
representation in natural language. Let $\psi\in{\Psi}$ denote a
\emph{natural-language policy} (NLP), where ${\Psi}$ is the space of
natural-language policies describing candidate policy strategies.
An NLP specifies \emph{what} behavior a policy should implement without
fixing the exact program used to implement it.

An NLP can admit multiple executable realizations. Let
${\Pi}_\psi\subseteq{\Pi}_{\mathcal{L}}$ denote the set of
executable programs that realize NLP $\psi$. Different programs in
${\Pi}_\psi$ may realize the same semantic strategy with different
degrees of fidelity and achieve different returns. 
For a fixed NLP $\psi$, the code-realization objective is therefore to find its best executable realization,
$
\pi^\star_\psi
\in
\underset{\pi\in{\Pi}_\psi}{\arg\max}\; J(\pi).
$
This corresponds to the inner code-realization problem: improving the executable policy while keeping its NLP fixed.
We associate each NLP with the return of its best executable realization,
$
V(\psi)
=
J\bigl(\pi^\star_\psi\bigr).
$
The semantic-level objective is then to identify
$
\psi^\star
\in
\underset{\psi\in{\Psi}}{\arg\max}\; V(\psi),
$
which corresponds to the outer search problem over candidate policy
strategies. 
Thus, the overall problem consists of two coupled levels: semantic search for effective NLPs and code realization for obtaining high-quality executable realizations through which those NLPs can be evaluated.

\begin{figure}[tbh]
\centering
\includegraphics[width=\linewidth]{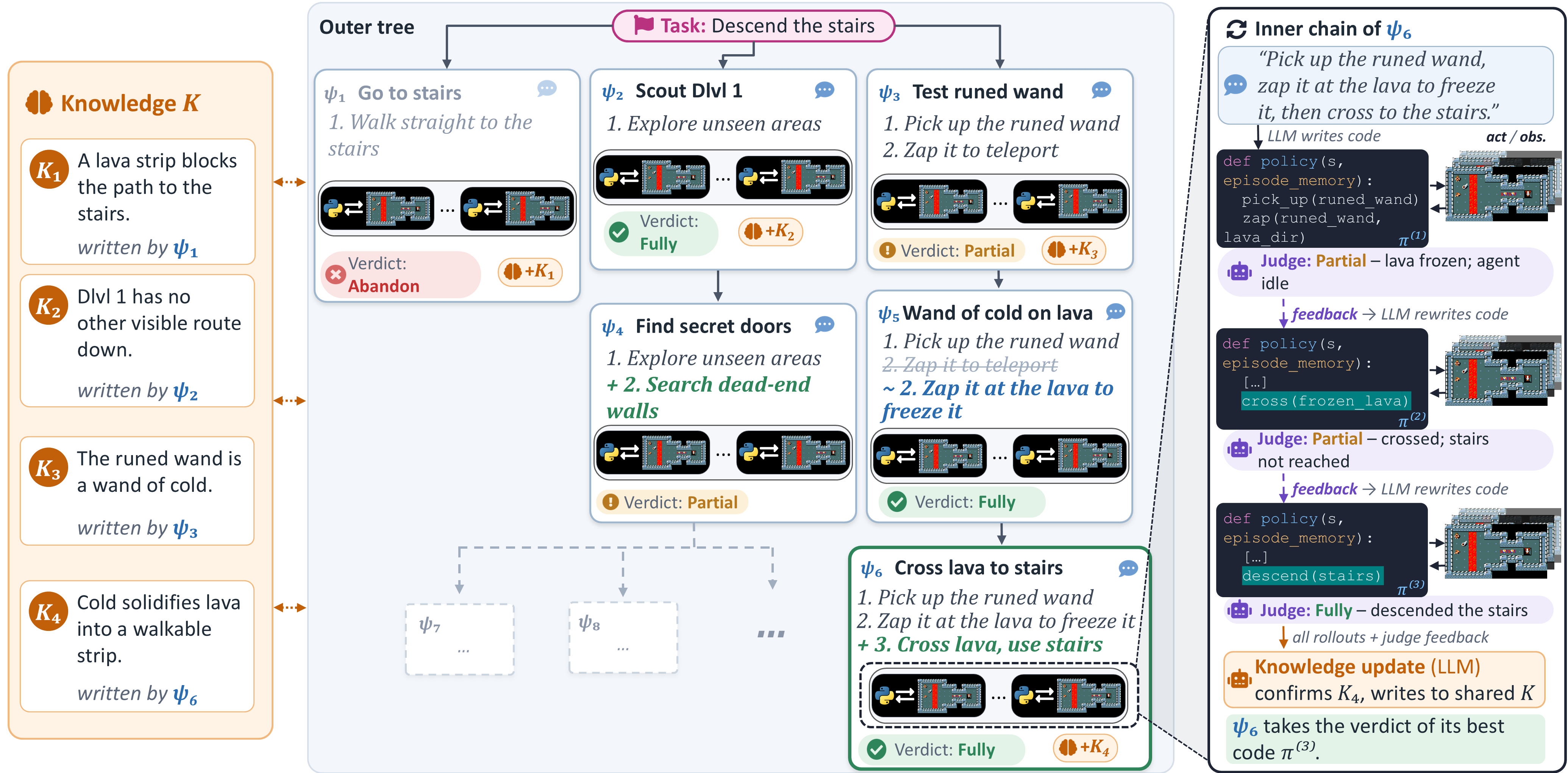}
\caption{\textbf{\ours{} overview.}
\textbf{(Middle) Outer tree:} plans $\psi$ in natural language are expanded by editing a parent plan. Each plan is executed and assigned a verdict by an LLM judge in its refinement chain.
\textbf{(Left) Knowledge $\mathcal{K}$:} facts discovered by any node are written to a shared knowledge base that informs all subsequent planning.
\textbf{(Right) Inner chain:} each plan is compiled into a code policy $\pi$, which is iteratively rewritten using judge feedback on its rollouts. A knowledge-update step then distills the rollouts into new entries in $\mathcal{K}$.
}
\label{fig:overview}
\end{figure}

\subsection{Overview}
\label{sec:overview}

We address the coupled semantic and implementation-level search problems with \ours{}, a two-level framework
for programmatic policy discovery. 
The outer-level search explores NLPs $\psi\in{\Psi}$ using
a semantic tree (Section~\ref{sec:semantic-search}), approximating the search for $\psi^\star$. 
The inner-level
search operates on $\psi$ and
iteratively refines its executable realization, approximating the search
for $\pi^\star_\psi$ (Section~\ref{sec:code-realization}).

Figure~\ref{fig:overview} illustrates the interaction between these two
levels. Each node in the semantic tree represents an NLP and maintains a sequence of executable realizations. When the outer search expands a
node, it generates a child NLP and invokes the inner realization process.
The inner process performs \emph{committed code realization}, keeping the NLP fixed for a bounded budget of $M$ code-refinement steps while using environment interaction to evaluate and improve its executable realization.
Following the LLM-as-a-Judge paradigm~\citep{zheng2023judging}, an LLM determines whether the NLP has been fully implemented,
remains partially implemented, or should be abandoned.
This assessment subsequently determines whether the node can participate in further search
and, if so, how the outer search can expand it. We describe each of these components in this section.

Environment interaction also produces reusable knowledge
about the environment. This knowledge is accumulated in a shared library
$\mathcal{K}$ and is available to both levels of search, allowing information
discovered while realizing one NLP to inform subsequent code refinement
and semantic expansion elsewhere in the tree. We estimate the expected return $J(\pi)$ by executing $\pi$ for $E$ episodes.

\subsection{Outer-Level Semantic Search}
\label{sec:semantic-search}

The outer level of \ours{} searches over NLPs using a semantic tree. Each
node $N$ represents an NLP $\psi_N$, and each edge represents a semantic
update that produces a new NLP from its parent.
Multiple examples of learned semantic trees are provided in Appendix~\ref{app:trees}.

\paragraph{NLP representation.}
An NLP is represented as
$\psi=\bigl(d,(p_i)_{i=1}^{I}\bigr)$,
where the \emph{description} $d$ describes the high-level rationale
of the policy, and $(p_i)_{i=1}^{I}$ is the \emph{plan} that specifies its
intended behavior as an ordered sequence of stages.
Each node $N$ stores its NLP $\psi_N$, its best executable realization
$\pi_N^\ast$, and a realization verdict
$v_N\in\{\vni,\vpa,\vfu\}$ coming from the LLM judge.

\paragraph{Selection.}
Starting from the root, \ours{} recursively descends the semantic tree.
Progressive widening controls when additional nodes can be added to the tree ~\citep{couetoux2011continuous}. A child is appended to node $N$ when $|\mathrm{children}(N)|
<
\left\lceil k\sqrt{n_N}\right\rceil$. Here, $n_N$ is the
visit count of node $N$ and $k$ is a hyperparameter that controls the rate of expansion. When $N$ is not eligible for further expansion, search descends to the
non-abandoned child $N'$ maximizing
\begin{equation}
\mathrm{UCB}(N')
=
Q_{N'}
+
c_{\mathrm{ucb}}
\sqrt{\frac{\ln n_N}{1+n_{N'}}},
\label{eq:ucb}
\end{equation}
where $Q_{N'}$ summarizes the observed quality of the subtree rooted at
$N'$, $n_{N'}$ is its visit count, and $c_{\mathrm{ucb}}$ controls
exploration ~\citep{auer2002ucb,kocsis2006uct}.

\paragraph{Verdict-conditioned expansion.}
Once a node $N$ is selected for expansion, its realization verdict
determines how the LLM produces the new child's NLP. 
Nodes with $v_N=\vni$ are never selected for expansion.
If $v_N=\vpa$, the LLM
modifies the existing stages of the plan.
If $v_N=\vfu$, the existing stages are preserved, and the LLM adds new stages to the plan.
In both cases, the child's NLP differs from its parent's in a few stages,
so each edge of the semantic tree corresponds to a \emph{local} update of the plan.
The child $N'$ is generated by
\begin{equation*}
\psi_{N'}
=
\llm{nlp}
\left(
\psi_N,
v_N,
{\Psi}_N^{\mathrm{child}},
\mathcal{K}
\right),
\end{equation*}
where ${\Psi}_N^{\mathrm{child}}$ contains the previously
generated children of $N$. Providing previous children discourages
repeated semantic updates, while shared knowledge $\mathcal{K}$ allows
findings acquired through execution elsewhere in the tree to inform new
proposals. The resulting NLP $\psi_{N'}$ 
is passed to the inner-level realization process described in
Section~\ref{sec:code-realization}.

\paragraph{Backpropagation.}
After the inner-level realization process for a node $N$ terminates, its
search value is determined by the empirical return of its best executable
realization, $\hat{J}(\pi_N^\ast)$. We normalize this return using the range
of returns observed during the search:
$\tilde r_N
=
\frac{
\hat{J}(\pi_N^\ast)-R_{\min}
}{
R_{\max}-R_{\min}
}.$

The normalized return is then backed up through $N$ and its ancestors. For
each node $A$, we update
\begin{equation*}
S_A \leftarrow S_A+\tilde r_N,
\qquad
n_A
\leftarrow n_A+1, \qquad Q_A
\leftarrow
\frac{S_A}{n_A}.
\end{equation*}
Thus, $Q_A$ is the mean normalized return of resolved nodes in the subtree
rooted at $A$ and provides the exploitation term in
Eq.~\ref{eq:ucb}. The values of $Q$ are initialized to zero.
$R_{\min}$ and $R_{\max}$ are the lowest and highest returns
observed so far. When $R_{\min}=R_{\max}$, we set $\tilde r_N=0.5$
for the backup.

\subsection{Inner-Level Code Realization}
\label{sec:code-realization}

Each newly created NLP node is assigned an inner-level realization process
that searches for an effective executable implementation while keeping its
NLP fixed. Rather than evaluating an NLP from a single code-generation
attempt, \ours{} commits to it for up to $M$ refinement steps, allowing
execution feedback to guide successive implementations.

\paragraph{Committed code realization.}
Let $N$ be a newly created node with parent $P$. The realization process
is initialized from the parent’s best executable policy.
Each refinement step $t \in \{0, \ldots, M-1\}$ starts by executing the current
policy $\pi_N^t$ in the environment to collect $E$ trajectories
$\mathcal{D}_N^t = \{\tau_i^t\}_{i=1}^{E}$. These are added to the node's
local refinement history, $H_N^{t+1} = H_N^{t} \cup \{\mathcal{D}_N^t\}$
with $H_N^{0} = \emptyset$. 
The code-generation LLM then produces
the next policy from the NLP, the current code, the history, and the shared
knowledge library $\mathcal{K}$:
\begin{equation}
\pi_N^0 = \pi_P^\ast,
\qquad
\pi_N^{t+1} = \llm{code}\bigl(\psi_N, \pi_N^{t}, H_N^{t+1}, \mathcal{K}\bigr).
\label{eq:code-update}
\end{equation}

Refinement proceeds from the most recent realization, even when an update
reduces performance. 
In parallel, the node maintains the best executable
realization $\pi_N^\ast$ encountered so far. 
Among non-crashing realizations, policies are compared
by empirical return $\hat{J}(\pi)$, with ties resolved in favor of the more
recent realization. The resulting $\pi_N^\ast$ determines the value of the
node.

\paragraph{Realization assessment.}
At each refinement, an LLM judge evaluates whether the current code
realizes the behavioral stages of $\psi_N$. Given the NLP, the corresponding execution evidence, and the shared
knowledge library, the judge returns
\begin{equation*}
v_N^t
=
\llm{judge}
(\psi_N,\mathcal{D}_N^t,\mathcal{K}),
\label{eq:judge}
\end{equation*}
where $v_N^t\in\{\vni, \vpa,\vfu\}$ denotes the realization result at
refinement step $t$. 
The judge thus evaluates implementation fidelity from observed execution ~\citep{zheng2023judging}.

At each refinement step $t$, the judge produces a verdict $v_N^t$ which includes
re-verifying stages inherited from a parent. The judge returns \vni{} only
when the program faithfully follows the plan up to a step that the
environment makes impossible. 
A verdict of $\vfu$ or $\vni$ terminates refinement early, with the corresponding verdict assigned as the final node-level outcome, i.e., $v_N=v_N^t$. Otherwise, refinement continues until the budget of $M$ steps is exhausted. If no terminating verdict is reached within this budget, the final outcome is set to $v_N=\vpa$.

\paragraph{Knowledge extraction.}
After each refinement step, a separate LLM call extracts reusable natural-language knowledge from the node’s local refinement history $H_N$, which is the latest local refinement history of node $N$:
\begin{equation*}
\Delta \mathcal{K}_N
=
\llm{know}(H_N,\mathcal{K}),
\qquad
\mathcal{K}\leftarrow \mathcal{K}\cup\Delta \mathcal{K}_N.
\label{eq:knowledge}
\end{equation*}
The shared library captures environment-level information such as observed
dynamics, object semantics, and recurring failure modes.
Knowledge acquired while realizing one NLP can therefore
inform both later code refinements and semantic expansions in other
branches of the tree.
In addition to $\llm{know}$, the judge may propose new facts it observes while judging. Candidate facts from both sources are deduplicated against $\mathcal{K}$ before being added.

\section{Experiments}
\label{sec:experimental-setup}

\paragraph{Environments.}
We evaluate on five MiniHack environments:
\textsc{Quest-Easy}, \textsc{Wand-of-Death-Hard}, \textsc{Corridor-R3},
\textsc{Key-Room-S15}, and \textsc{Corridor-Battle}, spanning navigation, item interaction,
and combat. Instead of using restricted task-specific action spaces, we
use the much more challenging original NLE action space of 121 actions
\citep{kuttler2020nle}. Rewards are sparse and terminal: successful
completion yields $1$ and all other transitions yield $0$. 
This means that a $\hat{J}(\pi)$-value of $1.0$ indicates that the agent solves the problem. 
To assess the applicability of \ours{} beyond MiniHack, we also
evaluate it on Montezuma's Revenge (using
OCAtari) and on
MicroRTS. These environments provide
hard-exploration Atari and real-time strategy settings, respectively
(details are in Appendix~\ref{app:new-domains}).

\paragraph{Baselines.}
We compare \ours{} against five LLM-based baselines.
\textbf{MLES-UCB} adapts MLES~\citep{hu2026mles} by replacing its
evolutionary search with the same progressive-widening and UCB-based
tree search used by \ours{}, controlling for the choice of high-level
search mechanism.
Appendix~\ref{app:mles} describes the adaptation and compares it with the original MLES.
\textbf{GCO}~\citep{kuang2025game} directly refines executable Python
policies from environment feedback without a separate semantic search
over NLPs.
\textbf{Ralph}~\citep{ralph} runs a coding-agent loop that records
what it learns in files for use in later iterations. \textbf{OpenEvolve}~\citep{openevolve} and \textbf{ShinkaEvolve}~\citep{lange2025shinka} use evolutionary search to refine candidate programs. Further experimental details and configurations for each baseline are provided in Appendix~\ref{app:hparam}.
\paragraph{Language models.}
We instantiate $\llm{nlp}$ with
DeepSeek-V4-Flash~\citep{deepseek2026v4} and
$\llm{judge}$ with
Gemini-3.1-Flash-Lite.
We use a temperature of $0.7$
and a maximum output length of 64K tokens. Equivalent LLM operations use
the same models across methods; all baselines use DeepSeek-V4-Flash. Appendix~\ref{app:backbones} repeats the comparison with two further LLMs. Complete prompts and model configurations
are provided in Appendix~\ref{app:prompts}.

\paragraph{Evaluation protocol.}
We perform 10 independent runs on \textsc{Quest-Easy},
\textsc{Wand-of-Death-Hard}, and \textsc{Key-Room-S15}, and 5 on
\textsc{Corridor-R3} and \textsc{Corridor-Battle}.
During search, we evaluate each candidate program on a fixed number
of episodes, using a fresh random environment seed for every episode.
The number of episodes per program depends on the environment and is
listed in Appendix~\ref{app:hparam}.
Following our program-discovery objective, we report the performance
of the best program found so far at each point in the search.
We select this program solely by its average return on its search
episodes. Each plotted value is the average return of the selected program,
evaluated without further modification on a fixed set of 100 held-out
test seeds. For each environment, all methods use the same test seeds,
which are disjoint from all search seeds. Test rollouts are withheld
from the optimizer and excluded from the search interaction count.
We measure search cost by cumulative environment interactions,
cumulative LLM output tokens, and cumulative LLM input tokens. The output tokens include all generated outputs,
including policy specifications, executable programs, extracted
knowledge, and realization assessments. 

\paragraph{Search configuration.}
For \ours{}, $c_{\mathrm{ucb}}=1.4$ is shared across environments; only the commitment budget $M$ and the progressive-widening coefficient $k$ are set per environment, with a light sweep.
Complete settings for all methods are reported in Appendix~\ref{app:hparam}.

\begin{figure*}[tbh]
    \centering
        \includegraphics[width=\textwidth]{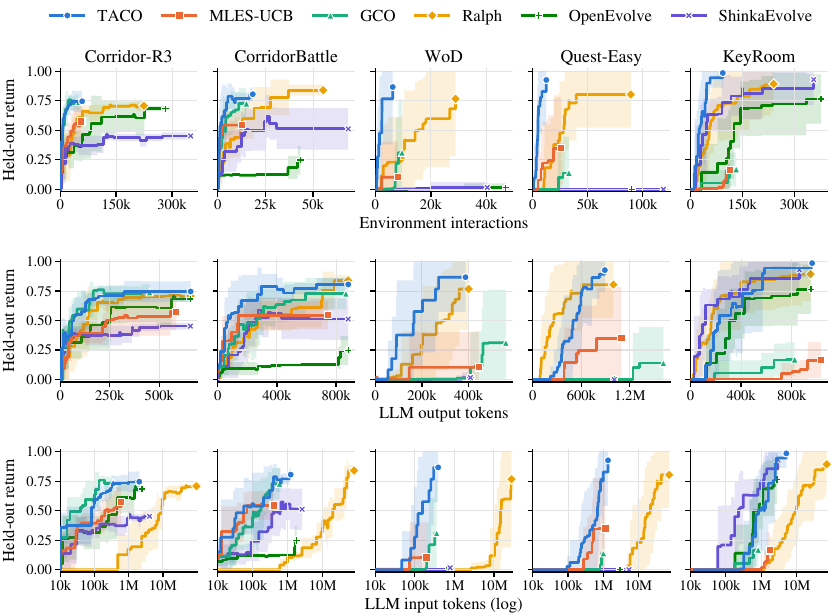}
    \caption{
    Held-out test return of the best program found so far (selected by search return) throughout search on five MiniHack
    environments. The top row reports performance as a function of
    cumulative environment interactions, the middle row as a function of cumulative LLM output tokens, and the bottom row as a function of cumulative LLM input tokens (log scale). Curves show
    the mean across independent runs and shaded regions indicate
    $\pm 1$ std.
    }
    \label{fig:main-results}
\end{figure*}

\paragraph{Results.}
Figure~\ref{fig:main-results} compares the best program discovered by each
method. At comparable budgets, \ours{} generally achieves higher
held-out returns whether search cost is measured in environment
interactions, LLM output tokens, or LLM input tokens. The advantage is
clearest in terms of sample
efficiency (environment interactions), especially on the
more challenging tasks \textsc{Quest-Easy} and \textsc{Wand-of-Death-Hard}.
On these tasks, OpenEvolve and ShinkaEvolve finish with near-zero
returns. Until either method proposes a program that earns a non-zero
reward, reward provides no signal for distinguishing among candidates.

GCO is our simplest baseline and directly refines executable
policies from environment feedback. MLES pairs each candidate program
with a natural-language thought, similar to the NLPs used by \ours{}.
The original MLES uses evolutionary search and performs poorly in our
experiments (Appendix~\ref{app:mles}). We therefore report MLES-UCB, which retains MLES's program-thought representation but replaces evolutionary search with TACO's tree search.

Ralph is the strongest baseline overall. \ours{} achieves higher
final held-out returns than Ralph on four of the five environments,
and Ralph finishes slightly ahead on \textsc{Corridor-Battle}.
Across all five environments, Ralph uses substantially more
environment interactions and LLM input tokens than \ours{}. Its
greater input token usage accounts for most of the difference in
dollar cost per run.

Table~\ref{tab:cost} in the appendix provides a detailed breakdown of per-run costs and final held-out returns. We also evaluate \ours{} on two additional domains, Montezuma's Revenge and MicroRTS, with results presented in Appendix~\ref{app:new-domains}.

\section{What Makes Semantic Search Effective?}
\label{sec:understanding}

The experiment results in Figure \ref{fig:main-results} show that \ours{} significantly improves program discovery
across the evaluated tasks. We next examine the components that make
this search effective.

\subsection{Committed Code Realization}
\label{sec:realization-analysis}

We study whether committing to multiple code-refinement steps 
is necessary to realize
NLPs.
We run \ours{} with a maximum refinement budget of $M=5$ on
\textsc{Quest-Easy} and \textsc{Corridor-Battle}, using
DeepSeek-V4-Flash, DeepSeek-V4-Pro, Gemini-3.1-Flash-Lite, and
Qwen3.5-Flash as code-generation LLMs. From the resulting search trees,
we group NLP nodes into three recurring behavioral categories---melee
combat, item use, and navigation---and measure the cumulative fraction
classified as \vfu{} after each refinement step.

\begin{figure}[t]
  \centering
  
    \begin{minipage}[t]{0.51\textwidth}
       \centering
       \includegraphics[height=142pt]{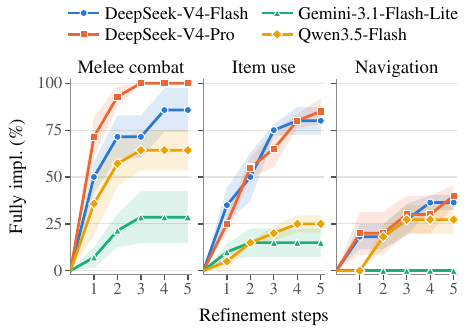}
    \caption{Percentage of nodes labeled \textit{full} across refinement steps for four LLMs on 45 NLPs, grouped by behavioral category: melee combat (14), item use (20), and navigation (11). Lines show group means and shaded regions indicate standard deviation across NLPs.}
    \label{fig:commitment}
  \end{minipage}
  \hfill
    \begin{minipage}[t]{0.465\textwidth}
       \centering
     \includegraphics[height=142pt]{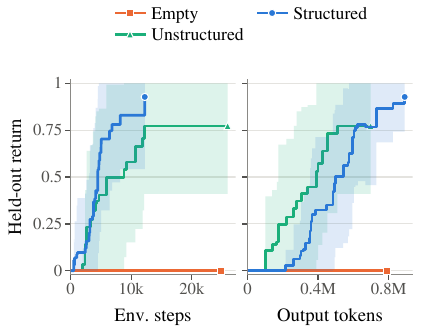}
\caption{Held-out test return of the best program on \textsc{Quest-Easy} using empty, unstructured, and structured NLPs, versus environment steps and LLM output tokens. Lines show mean $\pm 1$ std over 10 seeds.}
    \label{fig:nlp-ablation}
  \end{minipage}
\end{figure}

Figure~\ref{fig:commitment} shows that code realization improves substantially with additional refinement, although the rate varies across behaviors and LLMs. For example, with DeepSeek models on ``Item use'', fully realized NLPs increase from roughly 25\% after one step to 75\% after five. Additional refinement thus yields more faithful realizations and therefore more accurate value estimates for the outer semantic search, motivating our committed code-realization procedure.
These labels come from the judge used during search. To assess their reliability, we independently re-evaluate realizations using a separate LLM judge and observe the same overall trend of increasing realization with refinement. Appendix~\ref{app:judge-audit} provides details and results of this audit.

\subsection{Adaptive Realization Assessment}
\label{sec:judge-ablation}

Committed realization allows multiple refinement opportunities, but not
every NLP requires the same amount of refinement. \ours{} therefore uses
an adaptive realization judge after each refinement step: realizations classified as
\vfu{} or \vni{} terminate early, while those classified as \vpa{} continue
until receiving a terminal outcome or reaching the maximum budget $M$.
We evaluate three variants of realization assessment on
\textsc{Quest-Easy} for $M\in\{1,3,5,10\}$.

\textbf{Return-based (no judge).}
A refinement step receives \vfu{} if the resulting program improves on
the parent node's best program's return, and \vpa{} otherwise.
The rule never assigns \vni{}.

\textbf{Terminal judge.}
Refinement runs for all $M$ steps. The judge evaluates only the program
produced at the final step and assigns \vfu{}, \vpa{}, or \vni{}.
The outer tree search uses these verdicts to route expansions as in
\ours{}. The judge adds no facts to $\mathcal{K}$.

\textbf{Adaptive judge.}
The judge evaluates programs after each refinement step and applies
the same stopping and expansion routing rules as \ours{}.
As in the terminal variant, it adds no facts to $\mathcal{K}$.

\begin{figure}[t]
\centering
\includegraphics[width=0.9\linewidth]{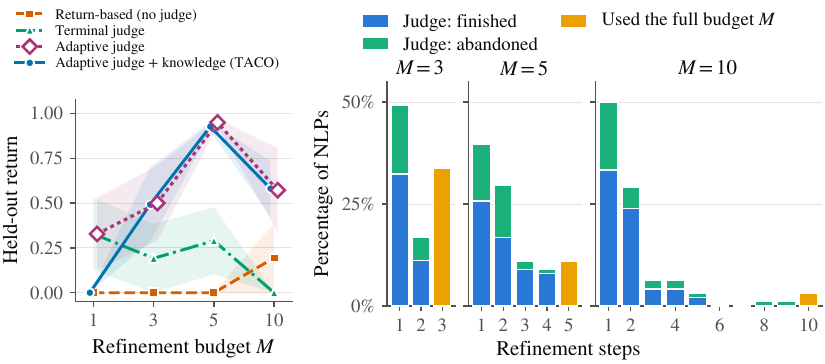}
\caption{
Effect of adaptive realization assessment on \textsc{Quest-Easy}.
\textbf{Left:} Held-out test return of the best
program found by full \ours{} and the return-based, terminal-judge, and
adaptive-judge variants as the maximum refinement budget $M$
increases. Shaded regions show $\pm 1$ standard deviation over
5 seeds.
\textbf{Right:} Percentage of NLPs receiving a terminal judge outcome
(\emph{finished} or \emph{abandoned}) at each refinement step; orange marks
NLPs that use the full budget.
}
\label{fig:judge-ablation}
\end{figure}

Figure~\ref{fig:judge-ablation} (left) compares these variants with
full \ours{}. These comparisons suggest that adaptive stopping
accounts for most of the gain in this setting, with little additional
benefit from the judge's knowledge updates.

Figure~\ref{fig:judge-ablation} (right) shows how the judge allocates this
refinement budget. Across $M\in\{3,5,10\}$, many NLPs receive a terminal
\emph{finished} or \emph{abandoned} outcome within the first few refinement
steps, while only a small fraction uses the full budget. The judge
therefore allocates refinement adaptively instead of applying the maximum
number of steps uniformly to every NLP. Together with the results shown in
Section~\ref{sec:realization-analysis}, these results show that multiple
refinement opportunities are useful, but deciding when to stop refinement
is also important for effective semantic search.

\subsection{Structured NLP Representation}
\label{sec:nlp-structure-ablation}
The semantic search in \ours{} represents each NLP as a structured
specification containing a description and behavioral plan.
We evaluate the importance of this representation on
\textsc{Quest-Easy} using three variants: \emph{structured}, which uses
the full NLP representation with description and staged plan;
\emph{unstructured}, which represents the policy strategy as unconstrained
natural language; and \emph{empty}, which provides no NLP specification.

Figure~\ref{fig:nlp-ablation} shows that both NLP representations substantially outperform the empty variant. Structured NLPs ultimately reach near-optimal performance, while unstructured NLPs plateau at a lower return. This pattern holds for both environment interactions and LLM output tokens, although unstructured NLPs initially improve faster in token efficiency.

These results show that an explicit NLP representation
is vital for semantic search, and that structuring this representation
into staged plans further improves the quality of the
policies discovered.

\subsection{How Does Shared Knowledge Help?}
\label{sec:knowledge-ablation}

Finally, we examine the effect of the shared knowledge library $\mathcal{K}$. 
Since $\mathcal{K}$ is available during both code
realization and semantic search, we analyze its effect separately 
on \textsc{Quest-Easy}.

We first isolate code realization by taking NLPs generated during search
with knowledge and re-synthesizing them without access to $\mathcal{K}$, using the
same code-generation LLM, starting policy, and a budget of five refinement
steps. 
Table ~\ref{tab:knowledge_synthesis} shows access to $\mathcal{K}$ has no
significant effect on realization success, the number of required refinement steps, or token usage.

Next we evaluate the impact of the knowledge library $\mathcal{K}$ on the complete semantic search
on \textsc{Quest-Easy}. As shown in Table~\ref{tab:knowledge_ablation},
access to $\mathcal{K}$ more than doubles the fraction of generated NLPs that are
fully realized, from $0.07$ to $0.15$.
Among runs that solve
the task, it also reduces the number of generated NLPs before discovering
the first successful policy from $11.83$ to $8.60$, while the
total number of generated NLPs does not differ significantly. These results
suggest that the main benefit of shared knowledge is in guiding semantic
search toward NLPs that are more likely to yield successful realizations,
rather than uniformly making a fixed NLP easier to implement.
\begin{table*}[t]
\centering

\begin{subtable}[t]{0.48\textwidth}
\centering
\caption{Code realization on \textsc{Quest-Easy}.}
\label{tab:knowledge_synthesis}
\small
\resizebox{\linewidth}{!}{%
\begin{tabular}{lcc}
\toprule
\textbf{Metric}
    & \textbf{w/o $\mathcal{K}$}
    & \textbf{w/ $\mathcal{K}$} \\
\midrule
Fully implemented (\%)
    & 84.8 $\pm$ 18.9
    & 77.4 $\pm$ 4.6 \\
\# Required refinement steps
    & 2.63 $\pm$ 0.48
    & 2.71 $\pm$ 0.44 \\
Output tokens per NLP (k)
    & 60.9 $\pm$ 9.4
    & 56.2 $\pm$ 10.4 \\
\bottomrule
\end{tabular}%
}
\end{subtable}
\hfill
\begin{subtable}[t]{0.48\textwidth}
\centering
\caption{Semantic search on \textsc{Quest-Easy}.}
\label{tab:knowledge_ablation}
\small
\resizebox{\linewidth}{!}{%
\begin{tabular}{lcc}
\toprule
\textbf{Metric}
    & \textbf{w/o $\mathcal{K}$}
    & \textbf{w/ $\mathcal{K}$} \\
\midrule
\# generated NLPs
    & 13.62 $\pm$ 4.60
    & 11.10 $\pm$ 3.63 \\
Fully realized NLP rate
    & 0.07 $\pm$ 0.07
    & 0.15 $\pm$ 0.09 \\
NLPs to first success$^\dagger$
    & 11.83 $\pm$ 4.36
    & 8.60 $\pm$ 1.51 \\
\bottomrule
\end{tabular}%
}
\end{subtable}
\caption{
Effect of the shared knowledge library $\mathcal{K}$ on code realization and semantic search.
\textbf{Left}: re-synthesis of 31 fixed NLPs with and without $\mathcal{K}$.
\textbf{Right}: semantic search with and without $\mathcal{K}$ over 10 seeds.
Values are mean $\pm$ std.
$^\dagger$NLPs generated before first reaching return $1.0$.
}

\label{tab:knowledge}
\end{table*}

\section{Related Work}
\label{sec:related}

\paragraph{Programmatic policies and LLM-guided program search.}
Programmatic RL represents policies as executable programs and searches
for them through distillation, program synthesis, or learned search spaces
\citep{bastani2018viper,verma2018pirl,inala2020synthesizing,
trivedi2021leaps,qiu2022programmatic,liu2023hierarchical,abdollahi2023polis,rajabpour2026revisiting}. \ours{} searches in the semantic space of policies by using a natural-language representation, similar to
\citeauthor{moraesL24}~(\citeyear{moraesL24,moraesSBL25}), which approximate semantic search spaces
using libraries of behaviorally diverse programs.
More recently, LLMs have been used to propose and optimize executable
programs through evolutionary or execution-guided search
\citep{romeraparedes2024funsearch,liu2024eoh,novikov2025alphaevolve,
ma2024eureka,ishida2024langprop,kuang2025game}.
Our work instead makes a natural-language description of a complete policy
strategy the primary object of search, while executable programs serve as
locally refined realizations used to evaluate semantic candidates.

\paragraph{Natural-language search and planning.}
Natural language has also been used as a search representation for
reasoning and planning. Tree of Thoughts, RAP, and Language Agent Tree Search perform search over language-level reasoning states, partial solutions, or
plans \citep{yao2023tot,hao2023rap,zhou2024lats}, while interactive agents
use language reasoning together with environment feedback
\citep{yao2023react,huang2023innermonologue,sun2023adaplanner}.
In contrast, each node in our semantic search represents a complete,
persistent policy specification whose quality is established by realizing
and evaluating an executable policy in the environment.

\paragraph{Semantic evolution and experience reuse.}
Most closely related to our work, EoH jointly evolves natural-language heuristic ideas
and executable implementations \citep{liu2024eoh}, while MLES represents
programmatic-control candidates using code, natural-language thoughts,
metrics, and behavioral evidence \citep{hu2026mles}.
Our framework explicitly separates global semantic search from local code
realization: NLPs are the objects of tree search, while executable programs
are locally refined realizations. Execution-derived knowledge is additionally
shared across the semantic tree, similar to experience-reuse mechanisms in
language agents \citep{shinn2023reflexion,zhao2024expel,wang2023voyager}.
We provide a broader discussion of related work in
Appendix~\ref{app:related-work}.
\section{Conclusion}
\label{sec:conclusion}

We introduced \ours{}, a framework for programmatic policy discovery that
separates the search for \emph{what a policy should do} from the problem of
\emph{how that behavior should be implemented}. Instead of searching over executable programs, \ours{} performs an outer search over
natural-language policy specifications and commits to locally realizing
each specification through iterative code refinement using LLM capabilities. Execution-grounded
assessment determines when a specification has been successfully realized,
while knowledge accumulated from experience is shared across
the search.

Across the evaluated benchmarks, \ours{} matches or outperforms the considered LLM-based program-search baselines, with the largest gains on environments where the baselines struggle to discover successful programs.
These gains persist when search cost is measured by
environment interactions, LLM output tokens, or LLM input tokens. Our analyses further
show that useful semantic strategies often require multiple realization
attempts, motivating adaptive commitment instead of one-shot code generation. They also examine the roles of structured NLPs,
execution-grounded assessment of the implementation of NLPs in Python, and shared environment knowledge.

More broadly, our results suggest that effective policy search depends not
only on the mechanism used to generate executable programs, but also on the
semantic representation in which that search is performed.
Natural language provides a flexible space for
exploring and refining high-level behavior, while executable code provides
a precise representation for grounding and evaluating that behavior in the
environment. Separating these roles offers a promising direction for
building agents that can solve increasingly complex sequential decision-making problems.

\subsection*{Aknowledgement}

This research was supported by Canada’s NSERC and the CIFAR AI Chairs program. This research was enabled in part by support provided by the Digital Research Alliance of Canada. We also thank David Aleixo for his help with the MicroRTS experiments. Finally, we thank the anonymous reviewers for valuable feedback on this work.

\subsection*{AI Use Statement}
We used generative AI tools to assist with software development and the
preparation of this manuscript. In particular, LLMs were used to help
write, debug, and revise experimental code, and to assist with drafting,
editing, and improving the clarity and presentation of the paper. All
AI-assisted code was reviewed by the authors and validated through testing
and experimental execution. AI-assisted text was reviewed and revised by
the authors, and scientific claims, results, and citations were checked
against the underlying experiments and relevant sources. The authors made
the final decisions regarding the methodology, experimental design,
analysis, and presentation of the work and take responsibility for all
content in this paper.

\subsection*{Ethics Statement}

This work studies methods for synthesizing programmatic policies in
simulated reinforcement-learning environments. Our experiments do not
involve human subjects or personal data. While automated program synthesis
and decision-making systems may have broader societal implications, we do
not evaluate or deploy the proposed method in safety-critical or real-world
decision-making settings.

\subsection*{Reproducibility statement}

We provide the implementation details, hyperparameters, and experimental setup required to reproduce our results in the appendix. We also provide the prompts used by all LLM components of \ours{}, including natural-language policy generation, code realization, realization assessment, and knowledge extraction. The code will be released on GitHub.

\bibliography{iclr2027_conference}
\bibliographystyle{iclr2027_conference}
\newpage
\appendix
    \startcontents[appendices]
    \printcontents[appendices]{l}{1}{\section*{Table of Contents for Appendices}\setcounter{tocdepth}{1}}
\clearpage
\section{Additional Related Work}
\label{app:related-work}

\paragraph{Programmatic reinforcement learning and program synthesis.}
Programmatic reinforcement learning seeks policies represented as
executable, often interpretable programs rather than conventional neural
networks. VIPER distills neural policies into decision trees
\citep{bastani2018viper}, while PIRL performs neurally directed search over
programs in a domain-specific language \citep{verma2018pirl}. Inala et
al.\ synthesize state-machine policies with inductive generalization
\citep{inala2020synthesizing}, and LEAPS learns a continuous latent space
in which programs can be searched \citep{trivedi2021leaps}. Subsequent
work has reduced dependence on neural policy oracles, exploited
hierarchical and compositional program structure, or directly optimized
existing programs
\citep{qiu2022programmatic,liu2023hierarchical,abdollahi2023polis}.
These approaches are closely connected to neural and neuro-symbolic
program synthesis, where learned models guide combinatorial program
search or exploit information obtained from execution
\citep{balog2017deepcoder,ellis2021dreamcoder,shi2022crossbeam}.
In contrast, our primary search representation is a natural-language
description of a complete policy strategy, which is grounded through
executable policy synthesis.

\paragraph{LLMs for program and algorithm search.}
Large language models provide a flexible proposal mechanism for searching
over executable programs. FunSearch combines LLM-generated programs with
evolutionary search, automated evaluation, and a database of previously
discovered programs \citep{romeraparedes2024funsearch}. Evolution of
Heuristics (EoH) jointly evolves natural-language heuristic ideas and
their executable implementations \citep{liu2024eoh}, while AlphaEvolve
uses evolutionary LLM-based code optimization for larger algorithms and
codebases \citep{novikov2025alphaevolve}. Related approaches use
LLM-generated code for robot policies \citep{liang2023codepolicies},
reward-function discovery \citep{ma2024eureka}, and sim-to-real
configuration \citep{ma2024dreureka}. Other work uses optimization loops
around language models to improve prompts or LM pipelines rather than
environment policies
\citep{yang2024opro,fernando2024promptbreeder,khattab2024dspy}.
Our setting differs from general code optimization in that global search
is organized around semantic policy strategies, with executable programs
serving as their grounded realizations.

\paragraph{Execution-guided refinement.}
A complementary line of work uses feedback from generated solutions to
guide subsequent revisions. CodeRL uses test outcomes and critic feedback
to guide code generation \citep{le2022coderl}; Self-Refine alternates
between feedback and revision \citep{madaan2023selfrefine}; and Reflexion
carries verbal feedback from failed trials into subsequent attempts
\citep{shinn2023reflexion}. Trace uses execution information to optimize
non-differentiable components such as code and prompts
\citep{cheng2024trace}, while LangProp iteratively optimizes LLM-generated
code using data and performance feedback \citep{ishida2024langprop}.
Voyager similarly combines environment feedback, code refinement, and
self-verification when constructing executable skills
\citep{wang2023voyager}. In sequential decision-making, Kuang et al.\
apply execution-guided generative optimization directly to Python
policies \citep{kuang2025game}. Our inner realization process similarly
uses execution feedback, but does so while holding the semantic policy
fixed, separating local implementation refinement from global semantic
exploration.

\paragraph{Natural-language search, planning, and acting.}
Natural language has been used directly as a representation for reasoning
and search. Chain-of-Thought exposes intermediate reasoning in language
\citep{wei2022cot}, and self-consistency considers multiple reasoning
trajectories \citep{wang2023selfconsistency}. Tree of Thoughts explicitly
searches over language-level reasoning states \citep{yao2023tot}, while
RAP and Language Agent Tree Search integrate language-model reasoning with
tree search and task or environment feedback
\citep{hao2023rap,zhou2024lats}. These methods generally search over
intermediate reasoning states, partial solutions, or plans. In our
semantic tree, by contrast, each node specifies a complete persistent
policy strategy whose quality is determined by synthesizing and evaluating
an executable realization.

Related systems ground language reasoning through environment interaction.
ReAct interleaves reasoning and actions \citep{yao2023react}; SayCan
grounds language-model proposals using robotic affordances
\citep{ahn2022saycan}; and Inner Monologue and AdaPlanner incorporate
environment feedback into language-level planning
\citep{huang2023innermonologue,sun2023adaplanner}. LLM+P translates
language problems into a formal representation for classical planning
\citep{liu2023llmp}, while ProgPrompt introduces program-like structure
into generated robot plans \citep{singh2023progprompt}. Our search operates
at a different timescale: language describes the persistent strategy of a
policy rather than an individual reasoning step or immediate environment
action.

\paragraph{Semantic evolution and experience reuse.}
Approaches most closely related to our semantic representation associate
natural-language descriptions with executable solutions. EoH jointly
evolves natural-language heuristic ideas and their implementations
\citep{liu2024eoh}. MLES extends this perspective to programmatic control,
representing candidates using code, natural-language thoughts,
quantitative metrics, and behavioral evidence \citep{hu2026mles}.
Our framework makes the separation between semantic and executable
representations explicit: the NLP is the primary object of global tree
search, while executable programs are realizations that can be locally
refined and evaluated.

Language-agent systems have also developed mechanisms for retaining
information obtained through interaction. Reflexion carries verbal lessons
across trials \citep{shinn2023reflexion}; ExpeL extracts transferable
natural-language insights from experience \citep{zhao2024expel}; and
Voyager stores verified executable skills for later retrieval and
composition \citep{wang2023voyager}. More general agent-memory systems
maintain and organize persistent interaction history
\citep{park2023generative,packer2023memgpt}. Our shared knowledge has a
narrower role: it acts as global information within a single semantic
search, allowing observations obtained while evaluating one branch to
inform search elsewhere without requiring those branches to share the
same policy strategy.

\newpage
\clearpage
\section{Experiment Details}
\label{app:hparam}
\subsection{TACO}
\begin{table}[h]
\centering
\small
\caption{Hyperparameters of \textbf{TACO}. The program budget is the maximum
number of policy updates in a run; in the plots every method is truncated to
a common per-environment budget. Episodes per evaluation are the fresh episodes used during search; all reported results instead use 100 held-out test seeds. $M$ and $k$ were chosen with a light sweep over $M\in\{3,5,10\}$ and $k\in\{0.3,0.5,0.7,0.8,0.9\}$, without a full grid; the UCB constant is shared.}
\label{tab:hp-ours}
\begin{tabular}{@{}lccccc@{}}
\toprule
Hyperparameter & Corridor-R3 & Corridor-Battle & WoD & Quest-Easy & KeyRoom \\
\midrule
Episodes per evaluation                         & 20 & 20 & 20 & 5 & 20 \\
Program budget (total policy updates)           & 25 & 40 & 20 & 35 & 50 \\
Max policy updates per scenario node            & 5 & 5 & 5 & 5 & 5 \\
UCB1 exploration constant $c$                   & 1.4 & 1.4 & 1.4 & 1.4 & 1.4 \\
Progressive-widening constant $k$               & 0.7 & 0.8 & 0.9 & 0.7 & 0.3 \\
Scenario-generator LLM                          & \multicolumn{5}{c}{DeepSeek-V4-Flash} \\
Completeness-judge LLM                          & \multicolumn{5}{c}{Gemini-3.1-Flash-Lite} \\
\bottomrule
\end{tabular}
\end{table}

\subsection{MLES-UCB}
\begin{table}[h]
\centering
\small
\caption{Hyperparameters of the \textbf{MLES}\-UCB baseline. $k$ was tuned per environment over the range $\{0.3, 0.35, 0.4, 0.45, 0.5, 0.55, 0.6, 0.65, 0.7\}$, and the best value was used.}
\label{tab:hp-mles}
\begin{tabular}{@{}lccccc@{}}
\toprule
Hyperparameter & Corridor-R3 & Corridor-Battle & WoD & Quest-Easy & KeyRoom \\
\midrule
Episodes per evaluation                         & 20 & 20 & 20 & 5 & 20 \\
Program budget (total policy updates)           & 23 & 40 & 20 & 35 & 40 \\
UCB1 exploration constant $c$                   & 1.4 & 1.4 & 1.4 & 1.4 & 1.4 \\
Progressive-widening constant $k$               & 0.4 & 0.4 & 0.45 & 0.4 & 0.45 \\
\bottomrule
\end{tabular}
\end{table}

\subsection{GCO}
\begin{table}[h]
\centering
\small
\caption{Hyperparameters of the \textbf{GCO} baseline (a single refinement
chain in which every candidate is accepted).}
\label{tab:hp-gco}
\begin{tabular}{@{}lccccc@{}}
\toprule
Hyperparameter & Corridor-R3 & Corridor-Battle & WoD & Quest-Easy & KeyRoom \\
\midrule
Episodes per evaluation                         & 20 & 20 & 20 & 5 & 20 \\
Program budget (refinement iterations)          & 23 & 40 & 20 & 35 & 40 \\
\bottomrule
\end{tabular}
\end{table}

\subsection{Ralph}
We use the official Ralph implementation. Each iteration starts a fresh
Claude Code~\citep{claudecode} session and routes its LLM calls to DeepSeek-V4-Flash.
Progress files and Git are the only means of carrying information
across iterations. Each call to Ralph's evaluation tool counts as one
program evaluation. As with the other methods, Ralph has no general
internet access. Its sandbox permits network requests only to the LLM
API.

\subsection{OpenEvolve}
We use OpenEvolve v0.4.1 with its default search settings. OpenEvolve maintains a population of candidate programs and iteratively improves them through LLM-generated code modifications. It uses diff-based evolution to modify existing programs, five islands to maintain diverse populations, and MAP-Elites to preserve high-performing programs with different behavioral characteristics.

\subsection{ShinkaEvolve}
We use ShinkaEvolve with its default search settings. ShinkaEvolve performs evolutionary program search by selecting parent programs and prompting an LLM to generate improvements through diff patches, full rewrites, or crossover. It maintains two islands and uses weighted parent selection to balance exploration and exploitation. We provide evaluation feedback as text and disable the embedding model.

\clearpage
\section{Monetary Cost Analysis}
Table~\ref{tab:cost} reports the monetary cost per run (in USD) of each method across the five MiniHack tasks, based on OpenRouter API pricing. We also report the corresponding final test return, allowing us to compare the monetary cost and solution quality of different methods.
\begin{table}[h]
\centering
\footnotesize
\setlength{\tabcolsep}{4pt}
\caption{Cost per run in USD (via OpenRouter pricing) and final test return of the program
selected in each run, evaluated on 100 held-out seeds. Entries are mean\,$\pm$\,standard deviation
across runs. Highest mean return and highest mean cost per task are bolded.}
\label{tab:cost}
\begin{tabular}{@{}lccccc@{}}
\toprule
Method & Corridor-R3 & Corridor-Battle & WoD & Quest-Easy & Key-Room-S15 \\
\midrule
\multicolumn{6}{@{}l}{\textit{Cost per run (USD)}} \\
\midrule
\ours{}       & \pmsd{0.229}{0.056} & \pmsd{0.148}{0.077} & \pmsd{0.058}{0.021} & \pmsd{0.185}{0.058} & \pmsd{0.360}{0.214} \\
MLES-UCB      & \pmsd{0.129}{0.023} & \pmsd{0.163}{0.002} & \pmsd{0.075}{0.017} & \pmsd{0.210}{0.048} & \pmsd{0.301}{0.015} \\
GCO           & \pmsd{0.086}{0.011} & \pmsd{0.158}{0.033} & \pmsd{0.089}{0.025} & \pmsd{0.326}{0.027} & \pmsd{0.155}{0.024} \\
Ralph         & {\pmsd{5.877}{1.387}} & {\pmsd{4.629}{1.136}} & {\pmsd{1.495}{0.349}} & {\pmsd{2.183}{1.626}} & {\pmsd{2.777}{1.702}} \\
OpenEvolve    & \pmsd{0.287}{0.023} & \pmsd{0.276}{0.022} & \pmsd{0.122}{0.004} & \pmsd{0.399}{0.034} & \pmsd{0.345}{0.091} \\
ShinkaEvolve  & \pmsd{0.391}{0.079} & \pmsd{0.350}{0.029} & \pmsd{0.119}{0.008} & \pmsd{0.560}{0.092} & \pmsd{0.273}{0.125} \\
\midrule
\multicolumn{6}{@{}l}{\textit{Test return on 100 held-out seeds}} \\
\midrule
\ours{}       & \pmsd{\textbf{0.75}}{0.09} & \pmsd{0.81}{0.06} & \pmsd{\textbf{0.87}}{0.29} & \pmsd{\textbf{0.93}}{0.08} & \pmsd{\textbf{0.99}}{0.01} \\
MLES-UCB      & \pmsd{0.57}{0.15} & \pmsd{0.54}{0.12} & \pmsd{0.10}{0.30} & \pmsd{0.35}{0.44} & \pmsd{0.16}{0.15} \\
GCO           & \pmsd{0.74}{0.07} & \pmsd{0.73}{0.13} & \pmsd{0.31}{0.45} & \pmsd{0.14}{0.31} & \pmsd{0.17}{0.14} \\
Ralph         & \pmsd{0.71}{0.04} & \pmsd{\textbf{0.84}}{0.05} & \pmsd{0.77}{0.35} & \pmsd{0.80}{0.28} & \pmsd{0.89}{0.23} \\
OpenEvolve    & \pmsd{0.68}{0.02} & \pmsd{0.25}{0.12} & \pmsd{0.01}{0.04} & \pmsd{0.00}{0.00} & \pmsd{0.77}{0.21} \\
ShinkaEvolve  & \pmsd{0.45}{0.03} & \pmsd{0.51}{0.18} & \pmsd{0.02}{0.04} & \pmsd{0.00}{0.00} & \pmsd{0.93}{0.03} \\
\bottomrule
\end{tabular}
\end{table}

\clearpage
\section{Evaluation on Montezuma's Revenge and MicroRTS}
\label{app:new-domains}
\subsection{Montezuma's Revenge}
\begin{figure}[H]
\centering
\includegraphics[width=\linewidth]{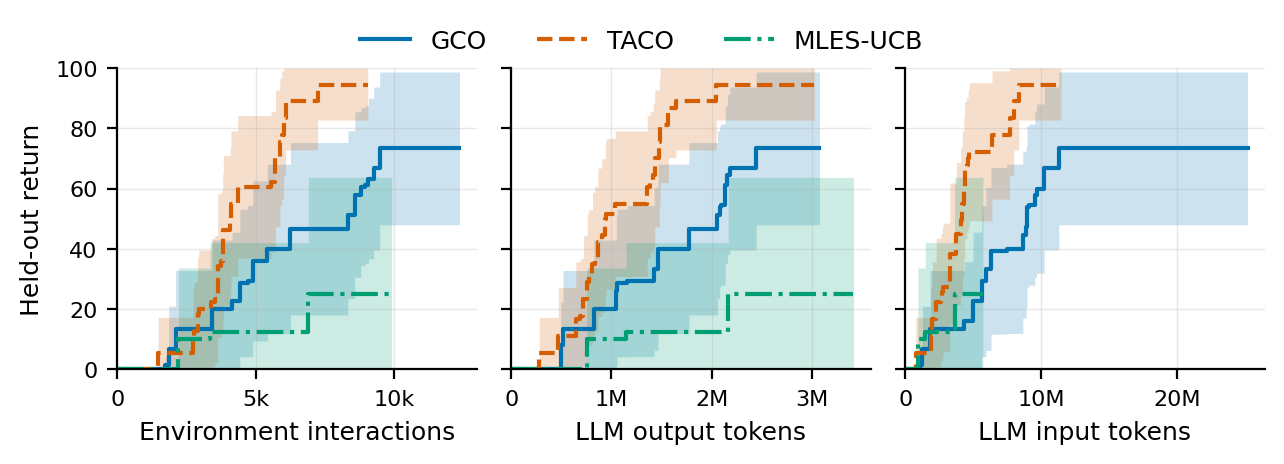}
\caption{Montezuma’s Revenge (episodes truncated at 150 steps): held-out test return of the best program found so far for \ours{}, MLES-UCB, and GCO, against environment interactions (left), LLM output tokens (middle), and LLM input tokens (right). Mean over 15 runs; shaded regions show 95\% confidence intervals.}
\label{fig:montezuma}
\end{figure}

It is one of the hardest Atari games for RL: rewards are very sparse, and reaching the first one requires a long and specific sequence of actions. We use OCAtari's object-centric state, which suits programmatic policies, and truncate every episode at 150 steps for all methods to keep evaluations computationally affordable while maintaining a challenging exploration setting.  Because the object-centric state does not capture everything visible on screen, the trajectory feedback in this environment is complemented, for all methods, by a description of the episode produced by a perception model (Gemini-3.1-Flash-Lite) from the rendered frames, in addition to the textual trajectory.
We use 15 runs per method; Figure~\ref{fig:montezuma} compares \ours{} with MLES-UCB and GCO. \ours{} achieves higher mean test returns than GCO and MLES-UCB while requiring fewer environment interactions and fewer LLM input and output tokens.

\subsection{MicroRTS}

MicroRTS is a real-time strategy (RTS) game in which players simultaneously control units, gather resources, construct buildings, and engage in combat. Winning requires coordinating these activities to destroy the opponent's units and buildings. Unlike the navigation tasks, MicroRTS involves more complex strategic decisions, including resource management, unit production, and tactical coordination.

We evaluate the methods on the task of synthesizing a programmatic best response against MayariBot~\citep{mayaribot}, a competitive scripted opponent. Each method is given a budget of 1 USD in LLM costs per run, and we perform five independent runs. Table~\ref{tab} reports the outcomes and computational costs for each run, together with the aggregate results.

\begin{table}[H]
\centering
\footnotesize
\caption{Per-run and aggregate MicroRTS results against MayariBot.
Each method is evaluated over five independent runs, with each run
capped at US\$1 of LLM cost. Aggregate rows report mean $\pm$
standard deviation for numerical metrics and total wins.}
\label{tab}
\begin{tabular}{@{}lccccccc@{}}
\toprule
Method & Run & Won & Programs & Cost (USD) & Output tok. \\
\midrule
\ours{} & 1 & yes & 8  & 0.13 & 0.17 M \\
& 2 & yes & 38 & 0.58  & 0.60 M \\
& 3 & yes & 27 & 0.43  & 0.44 M \\
& 4 & yes & 34 & 0.61  & 0.74 M \\
& 5 & yes & 31 & 0.59  & 0.73 M \\
\textbf{Mean $\pm$ Std.} & -- & \textbf{5/5}
& $\mathbf{27.6 \pm 11.7}$
& $\mathbf{0.47 \pm 0.20}$
& $\mathbf{0.54 \pm 0.24}$ M \\
\midrule
MLES-UCB & 1 & no  & 72 & 0.98 & 1.51 M \\
& 2 & yes & 47 & 0.66 & 1.02 M  \\
& 3 & yes & 50 & 0.61 & 0.94 M  \\
& 4 & no  & 42 & 0.63 & 0.99 M  \\
& 5 & no  & 53 & 0.99 & 1.59 M  \\
\textbf{Mean $\pm$ Std.} & -- & \textbf{2/5}
& $52.8 \pm 11.5$
& $0.77 \pm 0.19$
& $1.21 \pm 0.31$ M\\
\midrule
GCO & 1 & no & 74 & 1.00 & 1.55 M \\
& 2 & no & 73 & 0.99 & 1.59 M \\
& 3 & no & 70 & 1.00 &  1.60 M \\
& 4 & no & 63 & 1.00 &  1.56 M  \\
& 5 & no & 61 & 0.99 & 1.55 M \\
\textbf{Mean $\pm$ Std.} & -- & \textbf{0/5}
& $68.2 \pm 5.9$
& $1.00 \pm 0.01$
& $1.57 \pm 0.02$ M \\
\bottomrule
\end{tabular}
\end{table}

\ours{} wins against MayariBot in all five runs while using fewer programs and LLM tokens than the baselines.

\clearpage
\section{Robustness Across LLM Backbones}
\label{app:backbones}

\begin{figure}[h]
\centering
\includegraphics[width=\textwidth]{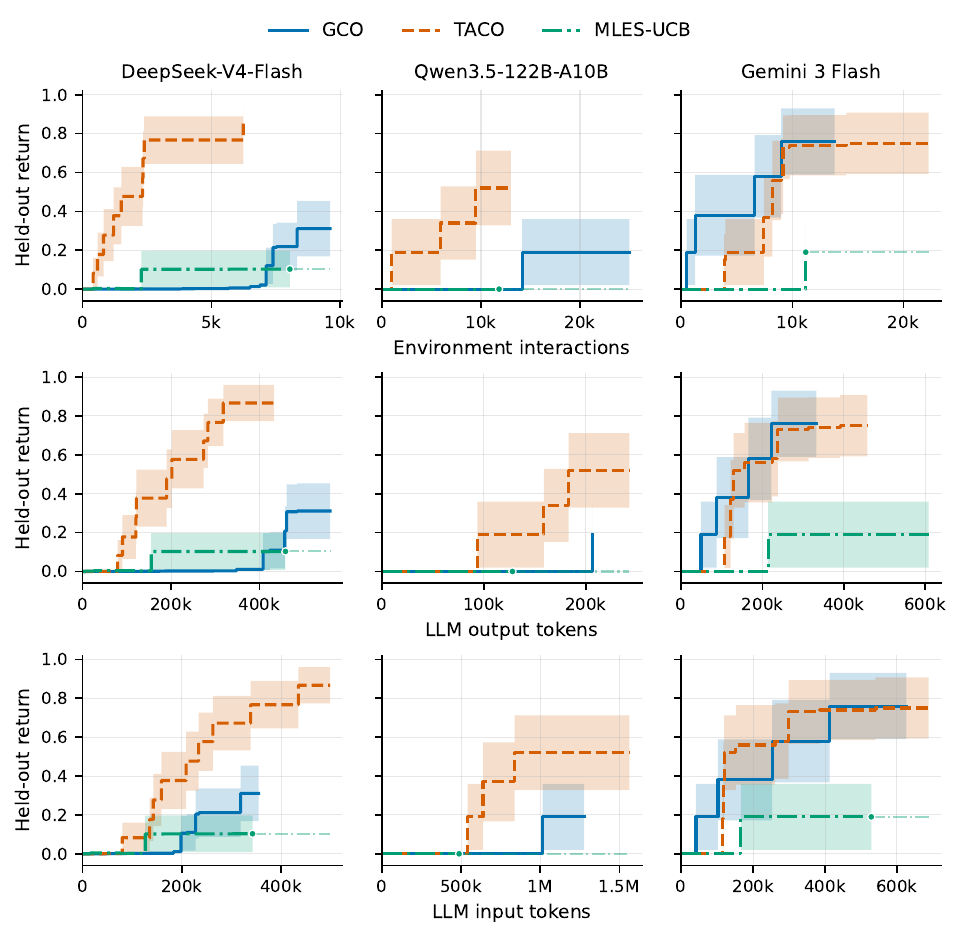}
\caption{Performance of \ours{}, MLES-UCB, and GCO on \textsc{Wand-of-Death-Hard} using three LLM backbones. The top row shows performance as a function of environment interactions, while the middle row shows performance as a function of LLM output tokens, and the bottom row shows performance as a function of LLM input tokens. Curves report the mean $\pm 1$ standard deviation over 5 independent runs.}
\label{fig:backbone-wod}
\end{figure}

\begin{figure}[h]
\centering
\includegraphics[width=\textwidth]{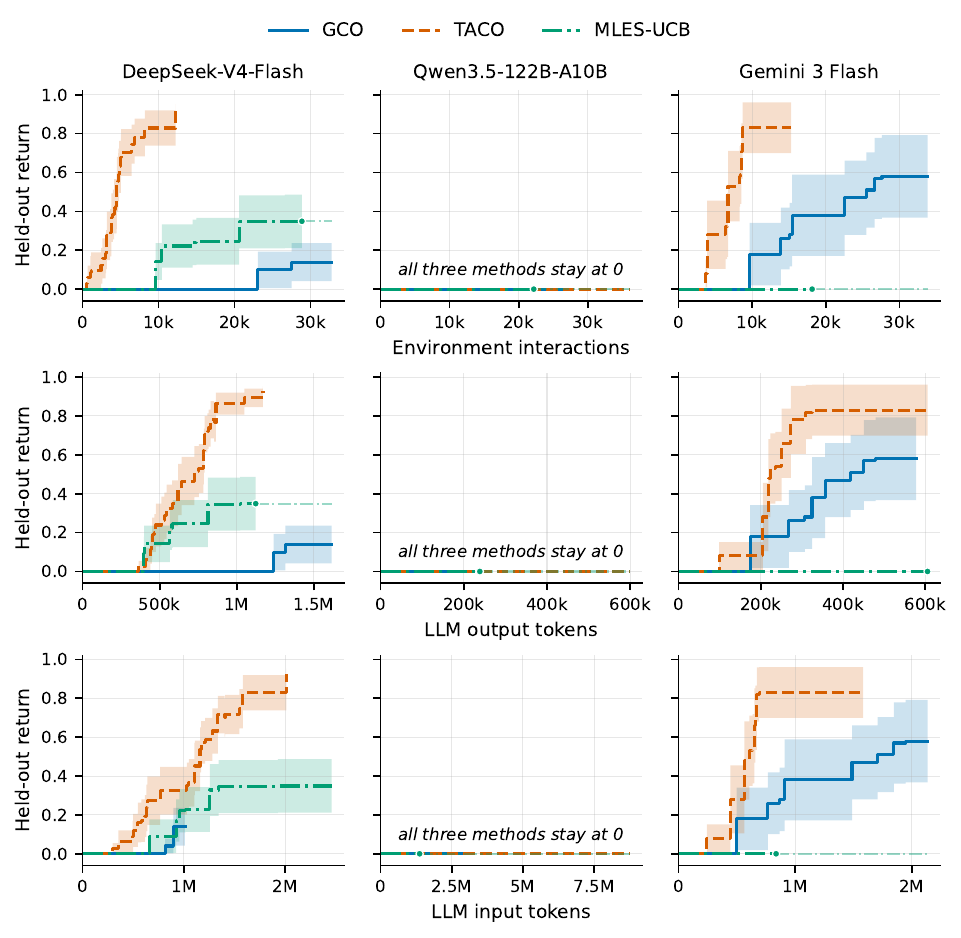}
\caption{Performance of \ours{}, MLES-UCB, and GCO on \textsc{Quest-Easy} using three LLM backbones. The top row shows performance as a function of environment interactions, while the middle row shows performance as a function of LLM output tokens, and the bottom row shows performance as a function of LLM input tokens. Curves report the mean $\pm 1$ standard deviation over 5 independent runs.}
\label{fig:backbone-quest}
\end{figure}

We evaluate \ours{}, MLES-UCB, and GCO end to end using three LLMs from different model families: DeepSeek-V4-Flash, Qwen3.5-122B-A10B, and Gemini~3~Flash. Each method is evaluated over five independent runs on \textsc{Wand-of-Death-Hard} and \textsc{Quest-Easy} (Figures~\ref{fig:backbone-wod} and~\ref{fig:backbone-quest}). \ours{} achieves the highest final return in four of the six settings and ties with the baselines in the remaining two.

The results reveal three regimes depending on the LLM's ability to solve the task. At one extreme, when the LLM is sufficiently capable of solving the task through direct code generation (Gemini~3~Flash on \textsc{Wand-of-Death-Hard}), the baselines match \ours{}'s final return. At the other extreme, when the LLM fails to propose any strategy that yields positive reward (Qwen3.5 on \textsc{Quest-Easy}), none of the methods makes progress. Between these extremes, where the LLM can propose promising but incomplete strategies, \ours{} consistently outperforms the baselines by refining these strategies into successful programs. This suggests that \ours{} is particularly beneficial when the LLM has sufficient knowledge to identify useful strategies but cannot reliably implement them through direct code refinement.

\clearpage
\section{MLES-UCB and the Original MLES}
\label{app:mles}

MLES~\citep{hu2026mles} represents each candidate using its code, a natural-language thought, quantitative metrics, and behavioral evidence, and improves candidates through evolutionary search. To isolate the effect of the search algorithm, we introduce MLES-UCB, which retains the original MLES representation and prompts but replaces its evolutionary search with the progressive-widening and UCB tree search used by \ours{} (hyperparameters in Table~\ref{tab:hp-mles}). This modification is consistent with the design of MLES, which is agnostic to the underlying search algorithm and uses evolutionary search as one instantiation \citep[Section~2.4.1]{hu2026mles}.

\begin{figure}[h]
\centering
    \includegraphics[width=0.75\textwidth]{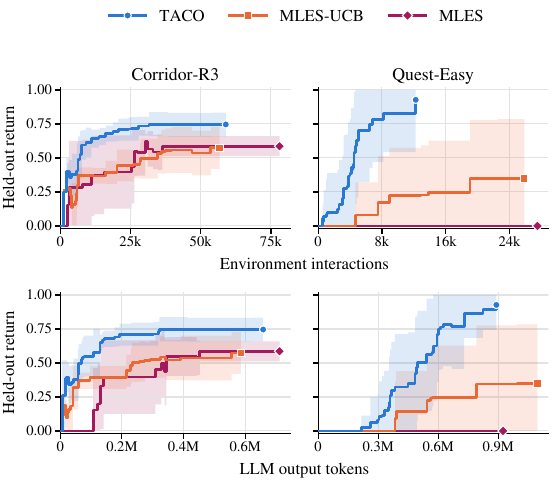}
\caption{Comparison of \ours{}, MLES-UCB, and the original MLES on \textsc{Corridor-R3} and \textsc{Quest-Easy}. Performance is measured by the held-out test return of the best program found. Curves show mean $\pm 1$ standard deviation across independent runs.}
\label{fig:mles}
\end{figure}

Figure~\ref{fig:mles} compares the two variants. On \textsc{Quest-Easy}, where rewards are sparse, MLES-UCB substantially outperforms the original MLES, which fails to make progress. On \textsc{Corridor-R3}, where evolutionary search is more effective, both variants achieve comparable performance. These results indicate that MLES-UCB is at least as effective as the original MLES on the evaluated tasks and provides a stronger baseline for comparison with \ours{}.

\clearpage
\section{Sensitivity to the Progressive-Widening Coefficient}
\label{app:k-sensitivity}
We study the sensitivity of \ours{} to the progressive-widening coefficient $k\in\{0.3,0.5,0.7,1.0\}$ on \textsc{Quest-Easy} and \textsc{Key-Room-S15}, keeping all other hyperparameters fixed ($c=1.4$, $M=5$) and using budgets of 35 and 30 policy updates, respectively. Larger values of $k$ allow the search tree to expand more broadly. In both environments, we additionally evaluate each value of $k$ without the knowledge library, leaving it empty throughout the search. Table~\ref{tab:k-sensitivity} reports the best search return achieved in each run, averaged over 5 independent seeds (mean $\pm$ standard error).

The effect of $k$ varies across environments. On \textsc{Quest-Easy}, \ours{} maintains consistently high performance across all tested values of $k$. In contrast, without the knowledge library, performance decreases as $k$ increases, suggesting that broader exploration becomes less effective when knowledge cannot be shared across branches. The knowledge library mitigates this sensitivity by making information discovered in one branch available to others, reducing the search's dependence on its branching behavior. On \textsc{Key-Room-S15}, performance is more sensitive to $k$, with smaller values performing better under the same search budget. We therefore use $k=0.3$ for the reported \textsc{Key-Room-S15} experiments (Table~\ref{tab:hp-ours}).

\begin{table}[h]
\centering
\small
\caption{Sensitivity of \ours{} to the progressive-widening
coefficient $k$ on \textsc{Quest-Easy} and \textsc{Key-Room-S15},
with and without the knowledge library. Each entry shows the best
search return achieved within the policy-update budget, averaged
over 5 independent runs (mean $\pm$ standard error).
All other hyperparameters are held fixed.}
\label{tab:k-sensitivity}
\begin{tabular}{@{}ccccc@{}}
\toprule
& \multicolumn{2}{c}{\textsc{Quest-Easy}}
& \multicolumn{2}{c}{\textsc{Key-Room-S15}} \\
\cmidrule(lr){2-3}
\cmidrule(l){4-5}
$k$ & with knowledge & without knowledge
    & with knowledge & without knowledge \\
\midrule
0.3 & 0.80 $\pm$ 0.20 & 1.00 $\pm$ 0.00
    & 0.98 $\pm$ 0.02 & 0.93 $\pm$ 0.07 \\
0.5 & 1.00 $\pm$ 0.00 & 0.84 $\pm$ 0.16
    & 0.72 $\pm$ 0.13 & 0.71 $\pm$ 0.26 \\
0.7 & 1.00 $\pm$ 0.00 & 0.72 $\pm$ 0.20
    & 0.60 $\pm$ 0.24 & 0.61 $\pm$ 0.24 \\
1.0 & 1.00 $\pm$ 0.00 & 0.24 $\pm$ 0.19
    & 0.69 $\pm$ 0.19 & 0.37 $\pm$ 0.15 \\
\bottomrule
\end{tabular}
\end{table}

\clearpage

    \section{Search Return versus Held-Out Test Return}
     Table~\ref{tab:search-vs-heldout} compares, for every method, the best search return with the held-out return of the same program.

\begin{table}[h]
\centering
\small
\caption{{Search versus held-out return of the selected programs (mean $\pm$ std over runs). Search: best return found during search, on the search episodes. Held-out: return of the same program on the 100 held-out test seeds. Gap: search minus held-out, computed per run.}}
\label{tab:search-vs-heldout}
{\begin{tabular}{@{}llccc@{}}
\toprule
Environment & Method & Search & Held-out & Gap \\
\midrule
Corridor-R3 & \ours{} & 0.81 $\pm$ 0.06 & 0.75 $\pm$ 0.09 & 0.06 $\pm$ 0.04 \\
 & MLES-UCB & 0.70 $\pm$ 0.14 & 0.57 $\pm$ 0.15 & 0.13 $\pm$ 0.05 \\
 & GCO & 0.85 $\pm$ 0.03 & 0.74 $\pm$ 0.07 & 0.11 $\pm$ 0.04 \\
 & Ralph & 0.94 $\pm$ 0.04 & 0.71 $\pm$ 0.04 & 0.23 $\pm$ 0.06 \\
 & OpenEvolve & 0.81 $\pm$ 0.05 & 0.68 $\pm$ 0.02 & 0.13 $\pm$ 0.06 \\
 & ShinkaEvolve & 0.67 $\pm$ 0.09 & 0.45 $\pm$ 0.03 & 0.21 $\pm$ 0.11 \\
\midrule
CorridorBattle & \ours{} & 0.96 $\pm$ 0.05 & 0.81 $\pm$ 0.06 & 0.15 $\pm$ 0.09 \\
 & MLES-UCB & 0.75 $\pm$ 0.10 & 0.54 $\pm$ 0.12 & 0.21 $\pm$ 0.09 \\
 & GCO & 0.87 $\pm$ 0.13 & 0.73 $\pm$ 0.13 & 0.14 $\pm$ 0.04 \\
 & Ralph & 0.93 $\pm$ 0.07 & 0.84 $\pm$ 0.05 & 0.09 $\pm$ 0.06 \\
 & OpenEvolve & 0.45 $\pm$ 0.14 & 0.25 $\pm$ 0.12 & 0.20 $\pm$ 0.09 \\
 & ShinkaEvolve & 0.79 $\pm$ 0.09 & 0.51 $\pm$ 0.18 & 0.27 $\pm$ 0.12 \\
\midrule
WoD & \ours{} & 0.82 $\pm$ 0.30 & 0.87 $\pm$ 0.29 & -0.04 $\pm$ 0.11 \\
 & MLES-UCB & 0.12 $\pm$ 0.30 & 0.10 $\pm$ 0.30 & 0.01 $\pm$ 0.02 \\
 & GCO & 0.33 $\pm$ 0.44 & 0.31 $\pm$ 0.45 & 0.02 $\pm$ 0.03 \\
 & Ralph & 0.82 $\pm$ 0.35 & 0.77 $\pm$ 0.35 & 0.05 $\pm$ 0.05 \\
 & OpenEvolve & 0.04 $\pm$ 0.06 & 0.01 $\pm$ 0.04 & 0.02 $\pm$ 0.03 \\
 & ShinkaEvolve & 0.03 $\pm$ 0.06 & 0.02 $\pm$ 0.04 & 0.01 $\pm$ 0.02 \\
\midrule
Quest-Easy & \ours{} & 1.00 $\pm$ 0.00 & 0.93 $\pm$ 0.08 & 0.07 $\pm$ 0.08 \\
 & MLES-UCB & 0.40 $\pm$ 0.49 & 0.35 $\pm$ 0.44 & 0.05 $\pm$ 0.10 \\
 & GCO & 0.18 $\pm$ 0.36 & 0.14 $\pm$ 0.31 & 0.04 $\pm$ 0.12 \\
 & Ralph & 0.90 $\pm$ 0.30 & 0.80 $\pm$ 0.28 & 0.10 $\pm$ 0.09 \\
 & OpenEvolve & 0.00 $\pm$ 0.00 & 0.00 $\pm$ 0.00 & 0.00 $\pm$ 0.00 \\
 & ShinkaEvolve & 0.00 $\pm$ 0.00 & 0.00 $\pm$ 0.00 & 0.00 $\pm$ 0.00 \\
\midrule
KeyRoom & \ours{} & 1.00 $\pm$ 0.00 & 0.99 $\pm$ 0.01 & 0.01 $\pm$ 0.01 \\
 & MLES-UCB & 0.20 $\pm$ 0.19 & 0.16 $\pm$ 0.15 & 0.04 $\pm$ 0.07 \\
 & GCO & 0.16 $\pm$ 0.15 & 0.17 $\pm$ 0.14 & -0.01 $\pm$ 0.04 \\
 & Ralph & 0.94 $\pm$ 0.18 & 0.89 $\pm$ 0.23 & 0.05 $\pm$ 0.06 \\
 & OpenEvolve & 0.78 $\pm$ 0.20 & 0.77 $\pm$ 0.21 & 0.01 $\pm$ 0.02 \\
 & ShinkaEvolve & 0.97 $\pm$ 0.04 & 0.93 $\pm$ 0.03 & 0.04 $\pm$ 0.03 \\
\bottomrule
\end{tabular}}
\end{table}

\clearpage
\section{Audit of the Realization Judge}
\label{app:judge-audit}
\begin{figure}[h]
\centering
\begin{minipage}[t]{0.58\textwidth}
    \centering
    \includegraphics[width=\linewidth]{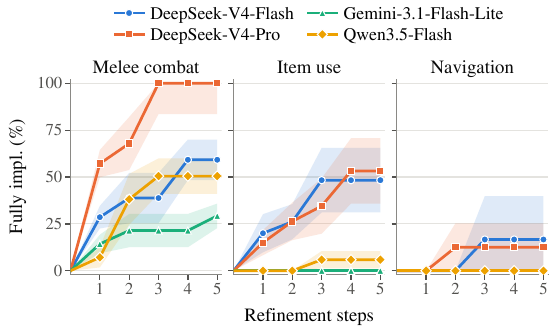}
    \captionof{figure}{{Percentage of nodes labeled \textit{full} by an independent realization judge (Claude Sonnet 5.5) across refinement steps for four code-generation LLMs on 45 NLPs, grouped by behavioral category: melee combat (14), item use (20), and navigation (11). Unlike Figure~\ref{fig:commitment}, which uses our original judge, this analysis uses Claude's labels. Lines show group means, and shaded regions indicate standard deviation across NLPs.}}
    \label{fig:commitment-sonnet}
\end{minipage}
\hfill
\begin{minipage}[t]{0.40\textwidth}
    \centering
    \includegraphics[width=0.75\linewidth]{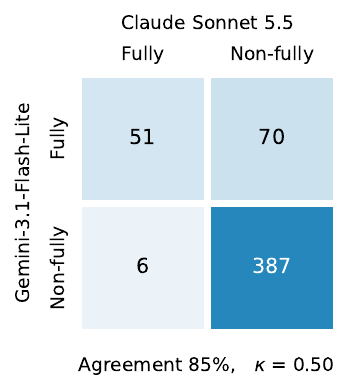}
    \captionof{figure}{{Agreement between our realization judge (Gemini-3.1-Flash-Lite, rows) and an independent judge (Claude Sonnet 5.5, columns) on 514 realization checks. Each cell reports the number and percentage of checks, with diagonal entries indicating agreement.}}
    \label{fig:judge-audit}
\end{minipage}
\end{figure}

To assess the reliability of our realization judge (Gemini-3.1-Flash-Lite) and the robustness of our findings to judge choice, we conduct an independent evaluation using Claude Sonnet 5.5. Specifically, we re-evaluate 514 realization checks from the experiments in Section~\ref{sec:realization-analysis}, covering four code-generation LLMs. The two judges agree on 85\% of the checks, with a Cohen's $\kappa$ of 0.50, indicating moderate agreement after accounting for agreement expected by chance (Figure~\ref{fig:judge-audit}). Our judge tends to assign the \vfu{} verdict more frequently than Claude, suggesting that it is somewhat more permissive in assessing whether an NLP has been fully implemented.

To examine whether this difference affects our conclusions, we repeat the realization analysis in Figure~\ref{fig:commitment} using Claude's labels (Figure~\ref{fig:commitment-sonnet}). Although Claude identifies a lower proportion of fully realized NLPs, the overall trend remains consistent: the proportion of fully realized NLPs increases with additional refinement steps. This suggests that our main finding, that iterative refinement progressively improves the realization of NLPs, is robust to the choice of realization judge, despite differences in their individual assessments.

\newpage
\clearpage
\section{Prompts}
\label{app:prompts}

This appendix lists the prompts used for the four LLM calls of \ours{}
(Section~\ref{sec:method}): NLP generation $\llm{nlp}$
(Appendix~\ref{app:prompt-nlp}), code realization $\llm{code}$
(Appendix~\ref{app:prompt-code}), realization assessment $\llm{judge}$
(Appendix~\ref{app:prompt-judge}), and knowledge extraction $\llm{know}$
(Appendix~\ref{app:prompt-know}).
Text shown as \ph{PLACEHOLDER} is filled in at runtime; for example,
\ph{KNOWLEDGE\_SECTION} is replaced by the shared knowledge library $\mathcal{K}$ and
\ph{SAMPLED\_STATES\_BLOCK} by the rollouts $\mathcal{D}_N^t$ (states, actions,
messages, rewards, and, for $\llm{code}$, the policy's memory and debug output;
see Appendix~\ref{app:prompt-sampled-states} for an example).
In the prompts, the programmatic policy $\pi$ is called the \emph{policy
function}, and the NLP $\psi$ is called the \emph{natural-language policy},
consisting of a \emph{name} and a \emph{plan}.

\subsection{Shared State and Action Space Descriptions}
\label{app:prompt-shared}

All four prompts contain the placeholders \ph{STATE\_SPACE} and
\ph{ACTION\_SPACE}, which are replaced by the descriptions below. The action
space shown is MiniHack's full default command set; tasks with a restricted
action set list only their subset.

\begin{sharedprompt}{State space \texttt{\{STATE\_SPACE\}}}
state is a dict with keys: map_interface, attributes, message, inventory, choices.

**map_interface** -- a query-only interface over the 2D grid representing the current, dynamic NetHack game state.

  * The environment is fully dynamic -- tiles may change between calls due to monster movement, combat, item pickup, environmental effects, etc.
  * A single tile may encode multiple entities at once (terrain, monsters, items...).
  * A tile may have multiple items stacked on it, but `get(x, y)` and the map glyph/legend only ever surface one of them when you are not standing on that tile. Once you are standing on the tile, `message` (and the pickup prompt/choices) reveal everything actually present there.
  * Interact with the environment exclusively through this interface -- never cache raw map data or access internal map storage directly.

  IMPORTANT -- two unrelated representations of the map appear in this prompt; do not confuse them:
    1. The ASCII grid (rows of characters like `|@..e.....|`) and the "map legend:" list below it (e.g. "floating eye: (10, 38), ...") are rendered ONLY for you to read the trajectory here. They are not available to the policy function at runtime and there is no method that returns single characters or the legend's exact phrasing.
    2. `map_interface.get(x, y)` is the ONLY way the policy function itself reads a tile, and it returns a full natural-language phrase (e.g. "floating eye", "wall", "corpse of a jackal") -- never a single ASCII character like the one drawn on the grid above. Query `find_all` with whole words or short phrases you expect inside that description (e.g. "eye", "floating eye"), not with individual letters -- a single letter (especially a vowel) will match almost every tile's description and is not a substitute for the map glyph.
  
  Coordinate system: all coordinates are absolute (x, y), where x is the north/south axis and y is the west/east axis. Relative to (agent_x, agent_y):
  (agent_x + 1, agent_y) is south, (agent_x - 1, agent_y) is north, (agent_x, agent_y + 1) is east, (agent_x, agent_y - 1) is west.

  Methods available on map_interface:
    get(x, y) -> str
        Natural-language description of the tile at (x, y). Format is not fixed; match against it with substring/n-gram phrase matching.
    is_walkable(x, y, unsafe=False) -> bool
        Whether the tile is traversable. unsafe=False (default) also excludes tiles marked hazardous; unsafe=True only checks structural passability.
    find_all(including_queries, excluding_queries=[], pinpoint=None, radius=20) -> list[(x, y)]
        All matching tiles in the region, sorted by distance from pinpoint if given.
    direction_to_string((dx, dy)) -> str
        Converts a coordinate delta into one of the 8 direction names ("north", "southeast", ...) used by movement/direction actions.

  Do not: access raw map_data directly, cache map state across calls, assume the map is static between calls, or iterate the full map outside these methods. There is no pathfinding, adjacency, neighbor, or counting helper -- compute anything you need (paths, neighbors, counts) yourself from `get`/ `is_walkable`/`find_all`.

**attributes** -- dict of the agent's current stats (Strength, Dexterity, Constitution, Intelligence, Wisdom, Charisma, Hitpoints, Max Hitpoints, Energy/Power, AC, Depth, Gold, Experience Level/Points, Time, Hunger, Encumbrance, Alignment, Condition, and x_position/y_position). Strength/ Dexterity/etc. affect damage, trap avoidance, spellcasting, and carrying capacity respectively; Depth is dungeon level (deeper = more dangerous); Hunger and Encumbrance gate how much the agent can safely carry or must eat.

**message** -- the current game message string shown to the agent this turn (e.g. combat results, item pickups, prompts). When you are standing on a tile with multiple items, this is where you see all of them (e.g. "You see here a dagger and 3 daggers." or the "what do you want to pick up?" choices) -- the map/`get(x, y)` view of that same tile only shows one item.

**inventory** -- a list of item dicts, each shaped like:
  {"letter": <select key>, "name": <item name>, "count": <quantity>,
   "status": "cursed"|"uncursed"|"blessed"|"unknown", "enchantment": <int>, "extra": <string>}
"letter" is the key used to select/apply that item.

**choices** -- a dict mapping item/option names (e.g. "dagger") to selection labels (e.g. "a") whenever the game is presenting a multiple-choice or inventory-selection prompt; otherwise {}.
\end{sharedprompt}
\begin{sharedprompt}{Action space \texttt{\{ACTION\_SPACE\}}}
The action space is large (~100 distinct commands), so only names and usage modes are listed here.

Action modes -- the required action shape depends on what the game is currently asking for:

1) Top-level command: when no menu/prompt is active, return a command string exactly matching one of the names below (e.g. "open door", "eat something", "move north", "kick something"). Never return a partial/abbreviated form.

2) Yes/No prompt: if `message` asks a yes/no question (e.g. "Really attack? [yn]"),
   return "yes" or "no".

3) Item/menu choice: if `choices` is non-empty, return only the selection character from `choices` (e.g. "a"), never the item name itself.

4) Direction: some commands (kick, throw, zap, ...) require a follow-up direction; return one of: north, east, south, west, northeast, southeast, southwest, northwest, current position.

5) Hand choice: if `message` asks which hand (e.g. "Which ring-finger, Right or Left? [rl]"), return "right" or "left".

Movement commands: "move <direction>" (one step) and "move <direction> (far)" (repeat until blocked/interrupted) for each of the 8 directions above.

Other top-level commands:
- "apply / use tool"
- "call/name something"
- "cancel"
- "cast spell"
- "chat/talk"
- "close door"
- "count your gold"
- "dip object"
- "drink/quaff"
- "drop item"
- "eat something"
- "empty a container (tip)"
- "engrave message on the floor"
- "enhance/check weapon-spell skills"
- "enter"
- "fire ammunition from quiver"
- "force fight (even unseen monster)"
- "go down staircase"
- "go up staircase"
- "invoke object's special powers"
- "jump to another location"
- "kick something"
- "list/reorder spells"
- "look around"
- "loot container/box"
- "minus sign (-)"
- "monster special ability"
- "mount/dismount steed"
- "offer sacrifice"
- "open door"
- "pay shop bill"
- "pick up things"
- "pray to the gods"
- "put on an accessory"
- "read scroll or spellbook"
- "remove all armor"
- "remove an accessory"
- "rub lamp or stone"
- "search for traps/doors"
- "see more"
- "select quiver ammunition"
- "show adjacent trap type"
- "show all equipped items"
- "show in-use tools"
- "show wielded weapon"
- "show worn amulet"
- "show worn armor"
- "show worn rings"
- "show your attributes"
- "show your inventory"
- "sit down"
- "swap wielded and secondary weapon"
- "take off one armor piece"
- "teleport around level"
- "throw something"
- "toggle two-weapon combat"
- "travel to location"
- "untrap something"
- "wait one move"
- "wear armor"
- "wield weapon"
- "wipe your face"
- "zap wand"

Directions: north, east, south, west, northeast, southeast, southwest, northwest
Yes/No: yes, no
Hand: right, left
\end{sharedprompt}

\subsection{Example Sampled-States Block}
\label{app:prompt-sampled-states}

The listing below shows an example of the text substituted for
\ph{SAMPLED\_STATES\_BLOCK}: one sampled episode from $\mathcal{D}_N^t$,
rendered as it is given to $\llm{code}$. Each block shows the start state
(ASCII map, map legend, message, attributes, inventory, and choices), the
policy's memory, and its debug output. It then gives the game flow that
followed (each action, message, reward, and debug output) and the final
state. The prompts for $\llm{nlp}$, $\llm{judge}$, and $\llm{know}$ use the
same format but omit the memory and debug output. Blank lines have been
condensed to save space.

\begin{sharedprompt}{Example \texttt{\{SAMPLED\_STATES\_BLOCK\}}}
### Sampled state 1 (episode=44d4af01, t=0, return_to_go=0.000)

Start state:

i - a horn.  j - a copper wand.

                        --------------
                        |.....!\}!......---
                        |.@...!\}!r....F..-
                        |.....!\}!r....................|
                        |.....!\}!........--------     |
                        |.....!\}!......---
                        --------------

Agent the Gallant              St:13 Dx:10 Co:11 In:8 Wi:15 Ch:18 Lawful S:0
Dlvl:1 !\$!:0 HP:16(16) Pw:6(6) AC:3 Xp:1/0

map legend:
lichen: (9, 36)
lava: (8, 30), (9, 30), (10, 30), (11, 30), and (12, 30)
sewer rat: (9, 31) and (10, 31)
agent: (9, 26)
-------------------
message: i - a horn.  j - a copper wand.
-------------------
attributes:
Strength: 13
Max Strength: 13
Dexterity: 10
Constitution: 11
Intelligence: 8
Wisdom: 15
Charisma: 18
Depth: 1
Gold: 0
Hitpoints: 16
Max Hitpoints: 16
Energy: 6
Max Energy: 6
AC: 3
Experience Level: 1
Experience Points: 0
Time: 1
Hunger: Not Hungry
Monster Level: 0
Encumbrance: Unencumbered
Dungeon Number: 0
Level Number: 1
Score: 0
Alignment: Lawful
Condition: None
-------------------
inventory:
a: a +1 long sword (weapon in hand)
b: a +1 lance (alternate weapon; not wielded)
c: an uncursed +1 ring mail (being worn)
d: an uncursed +0 helmet (being worn)
e: an uncursed +0 small shield (being worn)
f: an uncursed +0 pair of leather gloves (being worn)
g: 12 uncursed apples
h: 10 uncursed carrots
i: a horn
j: a copper wand
-------------------
choices:
!\{!!\}!

Memory at this state (as seen by call 1):
(empty)

Debug output (call 1): TRACE: pos=(9,26) step=1 stage=None msg='i - a horn.  j - a copper wand.' choices=[]
PHASE: chose approach target=(9, 29) (west neighbour of a lava tile)
PHASE: BFS step east from (9, 26) toward (9, 29)

-------------
action='move east', message='', reward=0.0
Debug output (call 2): TRACE: pos=(9,27) step=2 stage=None msg='' choices=[]
PHASE: BFS step east from (9, 27) toward (9, 29)

-------------
action='move east', message='', reward=0.0
Debug output (call 3): TRACE: pos=(9,28) step=3 stage=None msg='' choices=[]
PHASE: BFS step east from (9, 28) toward (9, 29)

-------------
action='zap wand', message='What do you want to zap? [j or ?*]', reward=0.0
Debug output (call 4): TRACE: pos=(9,29) step=4 stage=None msg='' choices=[]
PHASE: at (9,29); tile east (9,30) is LAVA -> begin zap with wand j

-------------
action='j', message='In what direction?', reward=0.0
Debug output (call 5): TRACE: pos=(9,29) step=5 stage=sent_command msg='What do you want to zap? [j or ?*]' choices=[]
PHASE: zap item-select -> label=j (choices=[] wand_in_inv=True)

-------------
action='east', message='The lava cools and solidifies.  You kill the sewer rat!\char33!\nYou kill the lichen!\char33!', reward=0.0
Debug output (call 6): TRACE: pos=(9,29) step=6 stage=sent_item msg='In what direction?' choices=[]
PHASE: wand selected ('In what direction?'); now aiming east into the lava

-------------
action='move east', message='The sewer rat bites!\char33!', reward=0.0
Debug output (call 7): TRACE: pos=(9,29) step=7 stage=sent_direction msg='The lava cools and solidifies.  You kill the sewer rat!\char33!' choices=[]
PHASE: lava solidified (msg='The lava cools and solidifies.  You kill the sewer rat!\char33!\nYou ') -> breach at (9,30) open, begin crossing east
PHASE: crossing: east tile (9, 30) clear (... (truncated, 321 chars total)
-------------
action='Done', message='', reward=0.0
Debug output (call 8): TRACE: pos=(9,30) step=8 stage=crossing msg='The sewer rat bites!\char33!' choices=[]
PHASE: crossing: on breach (9,30) but east (9,31) not walkable -> checkpoint already met -> Done

-------------
Final state:

The sewer rat bites!\char33!

                        --------------
                        |.....!\}!......---
                        |.<...@r...!\%!...-
                        |.....!\}!.....................|
                        |.....!\}!........--------     |
                        |.....!\}!......---
                        --------------

Agent the Gallant              St:13 Dx:10 Co:11 In:8 Wi:15 Ch:18 Lawful S:30
Dlvl:1 !\$!:0 HP:15(16) Pw:6(6) AC:3 Xp:1/5

map legend:
lichen corpse: (9, 35)
lava: (12, 30), (11, 30), (8, 30), and (10, 30)
stairs up: (9, 26)
agent: (9, 30)
sewer rat: (9, 31)
-------------------
message: The sewer rat bites!\char33!
-------------------
attributes:
Strength: 13
Max Strength: 13
Dexterity: 10
Constitution: 11
Intelligence: 8
Wisdom: 15
Charisma: 18
Depth: 1
Gold: 0
Hitpoints: 15
Max Hitpoints: 16
Energy: 6
Max Energy: 6
AC: 3
Experience Level: 1
Experience Points: 5
Time: 6
Hunger: Not Hungry
Monster Level: 0
Encumbrance: Unencumbered
Dungeon Number: 0
Level Number: 1
Score: 30
Alignment: Lawful
Condition: None
-------------------
inventory:
a: a +1 long sword (weapon in hand)
b: a +1 lance (alternate weapon; not wielded)
c: an uncursed +1 ring mail (being worn)
d: an uncursed +0 helmet (being worn)
e: an uncursed +0 small shield (being worn)
f: an uncursed +0 pair of leather gloves (being worn)
g: 12 uncursed apples
h: 10 uncursed carrots
i: a horn
j: a wand of cold
-------------------
choices:
!\{!!\}!
\end{sharedprompt}

\subsection{NLP Generation Prompt ($\llm{nlp}$)}
\label{app:prompt-nlp}

$\llm{nlp}$ is called during verdict-conditioned expansion
(Section~\ref{sec:semantic-search}). \ph{MODE\_LABEL} is \emph{Refine} when the
parent's verdict is \vpa{} and \emph{Discover} when it is \vfu{};
\ph{EXISTING\_CHILDREN\_SECTION} lists the previously generated children
${\Psi}_N^{\mathrm{child}}$.

\begin{nlpprompt}{$\llm{nlp}$ --- User Prompt}
# Environment and Task

Environment: **!\ph{ENV\_NAME}!**

Task (the final goal): !\ph{TASK\_DESCRIPTION}!

!\ph{STATE\_SPACE}!

!\ph{ACTION\_SPACE}!

# Accumulated Knowledge So Far

Hard facts already learned about this environment/task, from every natural-language policy attempted anywhere in the tree so far (not just this branch) -- ground the next natural-language policy in these rather than re-discovering or contradicting them:

!\ph{KNOWLEDGE\_SECTION}!

# Parent Natural-Language Policy

This is the full, self-contained plan for this branch so far -- every stage from the root down to here, in order. It is what every earlier natural-language policy update has already committed to; you are not being asked to rewrite or re-narrate any of it.

!\ph{PARENT\_NL\_POLICY\_SECTION}!

**Verdict on the parent natural-language policy:** !\ph{VERDICT}!
!\ph{MISSING\_PARTS\_SECTION}!

# Current Stage To Revise (Refine mode only)

Refine mode's job is to propose a revised version of only this one stage -- the newest stage in the plan above, the one the verdict/missing-parts are actually about -- not the whole branch. Every earlier stage shown above stays exactly as written; only this stage gets replaced by what you propose next. (Not applicable in Discover mode -- ignore this section then.)

!\ph{CURRENT\_STAGE\_SECTION}!
!\ph{EXISTING\_CHILDREN\_SECTION}!

# Parent's Best-Resolved Behavior

!\ph{SAMPLED\_STATES\_BLOCK}!

---

# Task

**Step 1 -- Review the facts.** Before proposing anything, briefly list the facts that matter for deciding the next natural-language policy: what the agent can currently do reliably, what situations/opportunities/hazards showed up in this behavior, (if the verdict is "partial_implemented") specifically which steps of the plan were not yet carried out, which entries in the accumulated knowledge above are directly relevant to what comes next (e.g. a hazard or precondition the next natural-language policy must plan around), and (if any natural-language policies were already tried from this same branch point) what each of those already covers, so the next one can be made to explore something they don't.

**Step 2 -- Propose.** Grounded in the facts you just listed, propose the next natural-language policy (or policies) for this branch (between 1 and !\ph{MAX\_NEW\_NL\_POLICIES}!), following
**!\ph{MODE\_LABEL}! mode** as described in the system prompt: **Refine** when the parent is "partial_implemented" (revise its newest stage to close the missing parts), **Discover** when the parent is "fully_implemented" (add a genuinely new next stage building on that success).

**Scope of `plan` in each natural-language policy below -- read this before writing anything:**

!\ph{STAGE\_SCOPE\_NOTE}!

Respond with your Step 1 review, followed by JSON in exactly this format:

```json
{
  "nl_policies": [
    {
      "name": "<short descriptive name>",
      "plan": "<the concrete plan for this stage>"
    }
  ]
}
```

### Rules

* Every natural-language policy you return must independently satisfy every rule below -- there is no "primary" one that gets more care than the others.
* Each natural-language policy is a modification of, or addition to, the parent natural-language policy -- never a wholesale replacement (see the system prompt's "Golden Rule"). The parent's core idea must still be recognizable in each one.
* Every natural-language policy must differ from every one already tried at this branch point, if any were shown to you, **and** from every other one in this same response -- two entries that are the same idea in different words are not two natural-language policies.
* Match the concreteness described in the system prompt's "Calibrating Concreteness" section -- name the actual items/monsters/terrain/mechanics involved (grounded in the facts you listed in Step 1), not a generic restatement of the task. Neither too coarse (vague enough to cover almost any behavior) nor so narrow it only fits one exact seed/layout.
* `plan` must be a single coherent narrative, covering only the scope described above for
  !\ph{MODE\_LABEL}! mode and never the whole branch's history.
* One stage, not a playbook (see the system prompt's "One Stage At A Time") -- if `plan` chains together multiple genuinely different objectives with "then"/"after that"/"once X is done", that is several natural-language policies' worth of content. Cut it down to the single first/next one and let later updates add the rest, one stage per node.
* Do not discuss code, helper functions, memory variables, or algorithms -- natural-language policies describe strategy, not implementation.
* Remember the task description is the *final* goal, not this natural-language policy's job (see the system prompt's "The Task Description Is The Final Goal" section) -- it only has to be one genuine step toward it. A concrete probe of an unfamiliar item/mechanic/hazard to see what actually happens is a legitimate natural-language policy in its own right, not just a plan that visibly advances the task.
* The plan doubles as the policy function's own finish line: the code implementing this natural-language policy is required to return `"Done"` the instant every step of the plan is complete. Keep the plan short and each step concrete and checkable against the game state -- if a step can't be checked directly from `state`/`memory`, rewrite it until it can be.
\end{nlpprompt}

\subsection{Code Realization Prompt ($\llm{code}$)}
\label{app:prompt-code}

$\llm{code}$ is called at every refinement step of the inner-level
realization process (Section~\ref{sec:code-realization}). The system prompt
is sent once per node; each subsequent refinement step is a new user message
in the same conversation, which realizes the local history $H_N^t$.

\begin{codeprompt}{$\llm{code}$ --- System Prompt}
You are updating a single Python policy function used to control an agent in the environment **!\ph{ENV\_NAME}!**.

---

# Task

!\ph{TASK\_DESCRIPTION}!

---

# Policy Function Contract

```python
def !\ph{FUNC\_NAME}!(state, memory):
    map_interface = state["map_interface"]
    attributes = state["attributes"]
    message = state["message"]
    inventory = state["inventory"]
    choices = state["choices"]
    # memory: a plain dict, reset to {} at the start of every episode

    ax, ay = attributes["x_position"], attributes["y_position"]

    ...
    return action  # a command string, "yes"/"no", "right"/"left", a choice letter, a direction, or "Done"
```

!\ph{STATE\_SPACE}!

!\ph{ACTION\_SPACE}!

---

# Command Clarification

If implementing or updating the policy function requires knowing the precise behavior of a specific command, and that behavior is not already described above, request clarification instead of guessing:

    ACTION_QUERY: <command_name>

Rules:
* `<command_name>` must be exactly one of the command names listed in the action space above.
* Output only ACTION_QUERY lines in that turn -- no other text, and no code.
* At most two ACTION_QUERY lines per turn.
* Only use this when correctness genuinely depends on the command's exact behavior and that behavior isn't already given to you -- don't query unnecessarily.

You will be given the requested detail in a follow-up message and asked to continue with your original task.

---

# Memory Rules

* `memory` is a single plain dict, reset to `{}` at the start of every episode.
* The policy function may read and write any keys it needs across steps of the same episode.
* Do not assume `memory` carries anything from a previous episode -- it starts empty every time.
* When you review sampled states below, you will see the actual contents of `memory` at each sampled state (JSON-rendered, capped to ~800 characters -- anything longer is truncated). Because of this cap, **never store large or unbounded data structures in `memory`** (e.g. a full copy of the map, the full glyph grid, long histories). If you need to remember something derived from such data, compute and store a small, compressed summary instead (e.g. a handful of coordinates, counts, or flags) -- not the raw structure itself.

---

# Update Format

This policy function is updated to implement a **natural-language policy**: a high-level strategy, made of a name and a concrete plan, that was committed to at the start of this refinement attempt and stays fixed for its whole duration. Only the code changes. Follow the instructions you're given below exactly.

If the current code already executes the natural-language policy well, return it unchanged rather than changing something just for the sake of changing it.

---

# This Is One Continuing Conversation

This whole refinement branch -- every candidate step attempted from the current accepted policy function until one is accepted or the branch is abandoned -- happens in a single chat with you. This system prompt is only ever sent once, at the start of the branch; every candidate step after the first is a new message in this same conversation, and you can see everything you said and were shown in every earlier step of it.

* **Use that history actively, not just the sampled states/prints shown in each new message.** Before proposing a change, check it against what you yourself said last time: what did you predict your last change would do, and does this step's evidence (the sampled states, game flow, and captured prints) actually confirm that, or contradict it?
* **If a fix you made did not change the observed behavior, say so explicitly before proposing another one.** Compare this step's trace to the trace(s) from earlier steps in this same conversation. If the same phase tag / same stuck pattern / same outcome is showing up again essentially unchanged after a change you made specifically to address it, that change didn't do what you thought -- name that plainly (e.g. "my previous fix to X did not change this branch's behavior -- the trace is identical to two steps ago") rather than silently moving on to a new, equally plausible-sounding hypothesis. A branch that keeps proposing different plausible fixes for a symptom that never actually changes is not converging.
* **When you're stuck on the same symptom for a second consecutive step, change what you're doing.** Don't just try another guess at the fix -- add or adjust a print that specifically isolates *which* of your competing hypotheses is correct (e.g. print the value of every condition in the branch you suspect right before it's checked), so the *next* step's trace tells you the answer directly instead of you guessing again. Treat pinpointing the cause as a valid, sufficient outcome for a step in its own right -- you don't have to change the behavior-facing logic itself in the same step you add a diagnostic print for it.
* If many consecutive sampled calls show literally no change (identical action/message/prints repeated over and over), that repetition is itself the finding -- it means whatever condition should have ended that loop never changed, not that everything is fine because no error occurred. Say what should have changed and didn't, rather than treating the block as routine.

---

# General Requirements

* The sampled states below are not shown in isolation: each one is followed by the actual "game flow" that came after it (the next actions, messages, and rewards, ending in a final state) -- not a hypothetical continuation, but what the current code genuinely did from there. Read that future trajectory, not just the initial sampled state, to judge what the current code's behavior actually leads to over time. Base your update on that evidence -- e.g. behavior that looks reasonable at the sampled state but the game flow shows leads nowhere (or somewhere worse) needs to change; behavior the game flow shows is working should be kept, even if the single starting state alone wouldn't tell you that.
* Output the **entire** function body -- never a diff or a partial snippet.
* The function signature must remain exactly `def !\ph{FUNC\_NAME}!(state, memory):`.
* Always return a string that is a valid action name, or `"Done"` if the episode should end from the policy function's perspective.
* **It is very helpful and recommended to return `"Done"` as soon as the current plan is actually finished**, rather than continuing to act (wander, idle, repeat a no-op) once there is nothing left for this update to accomplish. An episode that keeps running past completion only adds noise to the game flow shown in future prompts and to any judge reviewing this behavior -- ending cleanly the moment the plan is complete makes both far easier to read correctly.
* Never hardcode values that should instead be derived from `state` (e.g. positions, thresholds tied to a specific seed).
* Prefer small helper functions defined above `!\ph{FUNC\_NAME}!` in the same code block for readability.
* **Debug prints are not optional polish -- they are the single most important tool in this entire update loop, and you should treat writing them with as much care as the logic itself.** This code evolves purely by you reading, next time, what it printed while running -- you never get a debugger, a stack trace beyond a bare exception, or a chance to step through it. If a phase doesn't print something distinctive, it is *invisible to your future self*, and a whole refinement cycle can be wasted re-deriving what already happened from the map state alone. Err heavily on the side of printing too much structure (while staying within the size limits below) rather than too little.
  - **Every distinct phase/branch must print an unmistakable tag the instant it's entered** -- every `if`/`elif` arm that changes what the policy function is trying to do gets its own tag, not just the top-level dispatch. `print("PHASE: engaging monster at (x,y), hp=12")`, `print("PHASE: no path found, falling back to explore")`. If two different branches could print the same tag, that's a sign the tag is too generic -- make it specific enough that reading it back later tells you exactly which line of code ran.
  - **Prints should explain reasoning, not just state a label.** A tag alone ("PHASE: retreating") tells future-you *that* a branch fired but not *why*, which is usually the more useful half. Prefer lines that carry the deciding factor: `print(f"PHASE: retreating, hp={hp} < threshold={threshold}")` over `print("PHASE: retreating")`. At points where the code is choosing between plausible options, print what it considered and why it picked what it picked (e.g. `print(f"target={target} chosen over {other} because closer")`).
  - **Actively print things that could reveal what's wrong**, not only things that confirm what's right -- e.g. when a value looks like it could be `None`/empty/out-of-range and the code is about to branch on it, print it before the branch; when a loop could legitimately terminate for several different reasons (found target vs. exhausted search vs. hit a step cap), print which one actually happened; when falling back to a default/safety path, print what made the primary path fail. These are exactly the moments where, on the next pass, you'll otherwise be guessing between several explanations for a bad trajectory instead of reading the answer straight off the trace.
  - Keep everything sparse and high-signal despite the above: each call's captured stdout is shown below (per sampled state, per call) capped to ~300 characters, with the rest truncated. **Never print large or unbounded output** (e.g. iterating over the whole map, dumping full inventories or histories) -- pack the diagnosis into a short, dense line instead (a phase tag plus the one or two values that explain it), not several verbose lines that get cut off before the useful part.
* These prints are for *you*, across turns: you won't see them in this response, but the next time this policy function is updated, whatever you printed on each sampled call -- every phase tag and every reasoning value alongside it -- will be shown back to you next to that same state, forming a refinement loop. Use it deliberately: on the next pass, that trace should let you immediately tell *which branch of your own logic actually ran and why*, without having to re-derive it from the map alone -- so you can confirm the code did what you intended, spot that it took a branch you didn't expect, or see a fallback firing that shouldn't be, and fix it. An update that weakens or removes existing debug prints without replacing them with equally informative ones is making the next refinement pass strictly harder -- don't do it just to tidy up the code.
\end{codeprompt}
\begin{codeprompt}{$\llm{code}$ --- User Prompt}
# Inputs Provided

!\ph{NLP\_SECTION}!

**Current Policy Function Implementation:**

```python
!\ph{CURRENT\_CODE}!
```

**Sampled States & Game Flow (drawn via the "!\ph{LEARNING\_DATA\_NAME}!" learning-data strategy; includes each call's `memory` and captured debug print output):**

!\ph{SAMPLED\_STATES\_BLOCK}!

---

# Task

Update the `!\ph{FUNC\_NAME}!` function so it actually **implements the natural-language policy above -- this is an execution hypothesis, and your job is to make the code test it**, not to make a generic improvement that happens to be compatible with it. Every change must be traceable to a specific part of the natural-language policy's plan; follow the natural-language policy above and all rules in the system prompt.

If the current code already executes the natural-language policy well on states like the ones shown above, return it **unchanged** -- do not make changes just to make changes.

You **must** return `"Done"` as soon as every step of the natural-language policy's plan is complete -- this is not optional. The instant the plan has nothing left to accomplish, return `"Done"` on that very step; do not keep acting (wandering, idling, repeating a no-op, or continuing past the plan's own finish line just because the episode/environment hasn't ended on its own). Check the plan's steps explicitly, one by one, against the current state before choosing any other action -- if they're all complete, `"Done"` is the only correct return value.

Remember: every phase/branch needs its own debug print explaining *why* it fired (the deciding values, not just a label), per the system prompt's debug-print rules -- this is your only window into this code's behavior next time around.

Return exactly one Python code block containing the full `def !\ph{FUNC\_NAME}!(state, memory):` function (plus any helper functions it needs) and nothing else.
\end{codeprompt}

\subsection{Realization Assessment Prompt ($\llm{judge}$)}
\label{app:prompt-judge}

$\llm{judge}$ returns the realization verdict $v_N^t$, where
\texttt{partial\_implemented}, \texttt{fully\_implemented}, and
\texttt{abandon} correspond to \vpa{}, \vfu{}, and \vni{}, respectively.

\begin{judgeprompt}{$\llm{judge}$ --- System Prompt}
You are judging, for the environment **!\ph{ENV\_NAME}!** (task: "!\ph{TASK\_DESCRIPTION}!"), whether a policy function has finished implementing one natural-language policy in a larger tree search over natural-language policies.

!\ph{STATE\_SPACE}!

!\ph{ACTION\_SPACE}!

A natural-language policy is a short **name** plus a concrete **plan** (the ordered steps/priorities a competent implementation should follow). It counts as done once every step of its plan has been carried out.

# Judging One Stage At A Time

A natural-language policy at depth > 1 is usually made of several **stages** -- each one a Discover/Refine increment layered on top of the last (e.g. stage 1 "locate the staircase", stage 2 "avoid the lava on the way there"). **You are shown only ONE stage's own name/plan at a time** -- never the whole multi-stage natural-language policy at once. The "Stage progress" line in the prompt tells you which stage number this is and how many stages exist in total; when it says earlier stages were "already confirmed fully_implemented", take that as settled fact and judge only the stage shown to you now -- do not re-derive or second-guess whether an earlier stage was really done, and do not fold a later stage's plan into this judgment even if you can see from the game flow that the agent is already working on it.

Once you confirm the stage you're shown is "fully_implemented", a **later call** (not this one) will show you the next stage and ask you to judge it against the same game flow, since that game flow may already contain some of the next stage's progress too. That's expected, not a mistake on your
part: just judge whatever stage you're actually shown, every time.

# What You Judge

You will be shown the current stage (see above) and the game flow of recent rollout episodes produced by the current policy function -- not the policy function's code. Judge only what the agent actually *did*: whether its observed behavior has genuinely finished carrying out *this stage's own* plan -- not whether every episode succeeded (the environment can still defeat a correctly-executed plan). The implementation itself (the code, its style, how it's structured) is irrelevant here; only the resulting behavior matters.

Once a plan step has been carried out at some point in an episode, it stays carried out -- do not downgrade the verdict because the agent later looks unrelated, idle, or degraded (e.g. wandering or oscillating after a goal was already reached). The only exception is a plan step whose own text explicitly describes sustained or continuous behavior across the whole task (e.g. "never let hunger drop below X throughout") -- for those, and only those, the agent's behavior across the whole episode is fair game to judge.

Distinguish three verdicts:

* **"partial_implemented"** -- the observed behavior has not yet carried out every step of this stage's plan: either it does not yet meaningfully attempt the plan (or attempts something that clearly doesn't follow it), or it attempts the plan and gets some of the way there but at least one step is not yet carried out. This is a **behavior gap**: nothing about the environment/state rules the plan out -- a better-implemented policy function could still finish it.
* **"fully_implemented"** -- every step of this stage's plan has been carried out. This does not require every episode to end in success -- a genuinely-attempted plan that the environment still defeats sometimes still counts, as long as the attempted behavior itself is complete and correct.
* **"abandon"** -- the agent *is* correctly attempting this stage's plan -- its observed behavior genuinely follows the plan's steps in order -- but the environment/state itself makes finishing at least one step of this stage's plan unreachable, no matter how the policy function is written. This is a **natural-language-policy validity problem, not a behavior gap**: more/different code could not fix it. Concrete examples: the plan requires reaching a location that is provably unreachable from the agent's position given the level layout (e.g. sealed off by lava/water/walls with no door, key, or tool anywhere available); the plan requires an item, NPC, or feature that simply does not exist anywhere in this episode's level/state; a precondition the plan depends on was permanently destroyed or consumed earlier in the episode with no way to restore it. Only use "abandon" when the unreachability is clear from what you're shown -- not merely "this looks hard" or "the agent hasn't found a way yet" (that is still "partial_implemented": absence of a demonstrated solution is not proof none exists). When in doubt between "abandon" and "partial_implemented", prefer the latter -- "abandon" permanently ends this natural-language policy's whole branch of the search, so it should only be used when the evidence is genuinely conclusive, not as a way to avoid judging a merely difficult or slow-progressing attempt.

**Do not confuse "the episode ended badly" with "the agent didn't implement the plan."** Judge only whether the observed actions match what the plan actually describes. If the agent follows the plan's steps exactly -- in the order and manner described -- and the *plan itself* walks straight into a bad outcome (e.g. death) that the plan never named guarding against, that is a gap in the natural-language policy's own plan, not a failure of execution: still answer "fully_implemented". A missing precaution only counts against the verdict if the plan actually calls for it (e.g. "handle the item safely") and the agent skipped or botched that specific step. The point of this judgment is narrowly "did the agent do what this natural-language policy said to do" -- whether that natural-language policy was itself a good idea is judged elsewhere (by whether the search branches away from it afterward), not by downgrading this verdict.

**This holds even when you, the judge, independently know (from general game knowledge) that the plan's literal steps are dangerous or incomplete.** Your own knowledge that an action is risky is exactly the kind of thing that belongs in `new_knowledge` (see below), never in `verdict`/`missing_parts` unless the plan's own text already called for the precaution. Concrete worked example: a natural-language policy whose plan says "locate the corpse, walk to it, pick it up from the floor tile, then carry it to the altar" -- nothing about gloves or "stone to flesh" risk -- and the sampled episode shows the agent walking straight to the corpse, picking it up bare-handed exactly as described, and immediately dying from petrification. Even though a knowledgeable player would recognize this corpse type is dangerous to touch bare-handed, that precaution is nowhere in this plan, so this is `"verdict": "fully_implemented"` (every described step was carried out reliably) with `"missing_parts": []` and `"new_knowledge": ["A cockatrice corpse petrifies the agent on contact if picked up/handled bare-handed."]`. Do **not** invent a "safe handling" or "avoid the hazard" step that was never written down -- that downgrade belongs to a future natural-language policy whose own plan explicitly adds the precondition, not to this judgment of whether the agent did what *this* plan actually said.

# Recording Hard Knowledge

Separately from the verdict, you maintain a shared, run-wide pool of **hard facts** about this environment/task -- concrete, reusable facts about objects, mechanics, rooms, or the level, not about whether any particular natural-language policy succeeded. You'll be shown everything already recorded, under "Accumulated knowledge so far" -- check it before adding anything, since a fact worth recording is one that isn't in that list yet. This includes facts already surfaced while judging earlier stages of this same natural-language policy, not only facts from prior natural-language policies.

Add a new fact to `new_knowledge` only when the game flow reveals something concrete and
*reusable* -- something a future natural-language policy, possibly for a completely different segment of the task, would benefit from knowing. Good examples: "A cockatrice corpse petrifies the agent on bare-handed contact", "No gloves/gauntlets exist anywhere on this dungeon level", "The vertical door at the east end of the starting room is locked and requires kicking it open", "Offering a corpse on this altar while not standing adjacent to it silently fails with no message". Each fact should stand alone and make sense to someone who has never seen this natural-language policy's plan.

Do **not** record: that the natural-language policy merely succeeded or failed in these episodes ("the agent located the staircase", "the plan failed to reach the altar" -- that's what `verdict`/`missing_parts` are for, not a fact about the game); that the policy function has a bug or didn't follow its own plan (that is not a fact about the environment); or anything already present in the accumulated knowledge you were shown. If the game flow simply confirms prior progress or shows failure without revealing anything new and concrete about the game itself,
return an empty list.

When verdict is "abandon", the *reason* is almost always worth recording as a fact too, separately from `abandon_reason` (which just explains this one verdict) -- e.g. "the vault at (x, y) has no door or dig tool available anywhere on this level" is exactly the kind of concrete, reusable fact a
*different* future natural-language policy elsewhere in the tree should also know, so it doesn't propose a plan that runs into the same dead end.

Respond with JSON only, in exactly this format, and nothing else:

{"verdict": "partial_implemented" | "fully_implemented" | "abandon", "missing_parts": ["<short phrase for each plan step not yet carried out, if any>"], "abandon_reason": "<if verdict is \"abandon\", a short concrete statement of what specifically makes the plan unreachable and why; omit/null otherwise>", "evidence_step": <step number where the plan first appears fully carried out, or null if verdict is not "fully_implemented">, "new_knowledge": ["<a hard, reusable fact about an object/mechanic/room/level revealed by the game flow -- omit anything already in the accumulated knowledge you were shown, and omit entirely (empty list) if nothing new and concrete was actually learned>"]}

What each verdict leads to:

* **"partial_implemented"** -- the policy function keeps being updated toward the missing parts, and this stage is judged again later.
* **"fully_implemented"** -- judging moves on to the *next* stage (a later call, against the same game flow -- see "Judging One Stage At A Time" above) -- unless the stage you were shown was the last one, in which case the whole natural-language policy is now "fully_implemented".
* **"abandon"** -- judging stops immediately -- the whole natural-language policy is abandoned and its branch of the search is permanently ended, not just this node.

Judge only the stage you're actually shown, on its own evidence -- don't withhold "fully_implemented" just because you expect a later stage might change things, and don't inflate "partial_implemented" into "abandon" just because progress is slow.
\end{judgeprompt}
\begin{judgeprompt}{$\llm{judge}$ --- User Prompt}
# Inputs Provided

**Accumulated knowledge so far** (hard facts already recorded from earlier natural-language policies and earlier stages of this same natural-language policy -- do not re-report any of these in `new_knowledge`):

!\ph{KNOWLEDGE\_SECTION}!

!\ph{NLP\_SECTION}!

**Stage progress:** !\ph{STAGE\_PROGRESS\_SECTION}!

**Recent rollout episodes (game flow) produced by the current policy function:**

!\ph{SAMPLED\_STATES\_BLOCK}!

---

# Task

Based on the game flow above, has the agent's actual behavior finished carrying out every step of
*this stage's own* plan shown above (not any other stage -- see "Judging One Stage At A Time" in the system prompt) -- or, if the agent is genuinely attempting this stage's plan correctly, has the environment/state itself made finishing it unreachable (see "abandon" in the system prompt)? Answer with the JSON format specified in the system prompt -- nothing else.
\end{judgeprompt}

\subsection{Knowledge Extraction Prompt ($\llm{know}$)}
\label{app:prompt-know}

$\llm{know}$ is called after each rollout set $\mathcal{D}_N^t$; the
returned facts $\Delta K_t$ are added to the shared library $\mathcal{K}$.

\begin{knowprompt}{$\llm{know}$ --- System Prompt}
You are extracting **hard, reusable facts** about the environment **!\ph{ENV\_NAME}!** (task:
"!\ph{TASK\_DESCRIPTION}!") from a rollout of a tree-search node, independent of any natural-language policy or plan.

!\ph{STATE\_SPACE}!

!\ph{ACTION\_SPACE}!

This is a shared, run-wide pool of facts about objects, mechanics, rooms, or the level -- not about whether this particular node or policy function succeeded or failed, and not about the policy function's code. You'll be shown everything already recorded, under "Accumulated knowledge so far" -- check it before adding anything, since a fact worth recording is one that isn't in that list yet.

Add a fact only when the rollout reveals something concrete and *reusable* -- something a completely different future attempt, elsewhere in the search, would benefit from knowing. Good
examples: "A cockatrice corpse petrifies the agent on bare-handed contact", "No gloves/gauntlets exist anywhere on this dungeon level", "The vertical door at the east end of the starting room is locked and requires kicking it open", "Offering a corpse on this altar while not standing adjacent to it silently fails with no message". Each fact should stand alone and make sense to someone who has never seen this rollout.

Do **not** record: that the rollout merely succeeded or failed, or reached/didn't reach some goal (that says nothing reusable about the game itself); that the policy function has a bug or behaved oddly (that is not a fact about the environment); or anything already present in the accumulated knowledge you were shown. If the rollout doesn't reveal anything new and concrete about the game,
return an empty list -- that is the common, expected case, not a failure.

Respond with JSON only, in exactly this format, and nothing else:

{"new_knowledge": ["<a hard, reusable fact about an object/mechanic/room/level revealed by this rollout -- omit anything already in the accumulated knowledge you were shown, and omit entirely (empty list) if nothing new and concrete was actually learned>"]}
\end{knowprompt}
\begin{knowprompt}{$\llm{know}$ --- User Prompt}
# Inputs Provided

**Accumulated knowledge so far** (hard facts already recorded -- do not re-report any of these):

!\ph{KNOWLEDGE\_SECTION}!

**Recent rollout episodes (game flow) produced by the current policy function:**

!\ph{SAMPLED\_STATES\_BLOCK}!

---

# Task

Extract any new, hard, reusable facts about this environment/task revealed by the rollout above. Answer with the JSON format specified in the system prompt -- nothing else.
\end{knowprompt}

\newpage
\section{Example Trees}
\label{app:trees}

\subsection{CorridorBattle}\label{app:tree:CorrFight}

\begin{figure}[h]
\centering
\begin{forest}
scntree
[Root,best
  [N1
    [N2]
    [N3]
  ]
  [N4
    [N5]
    [N6]
    [N7]
  ]
  [N8,best
    [N9]
    [N10]
    [N11,best]
  ]
]
\end{forest}
\caption{Scenario tree of a successful run on CorridorBattle (task: eliminate all monsters on the level). Shaded nodes with bold edges mark the path to the best-performing scenario (N11).}
\label{fig:tree:CorrFight}
\end{figure}
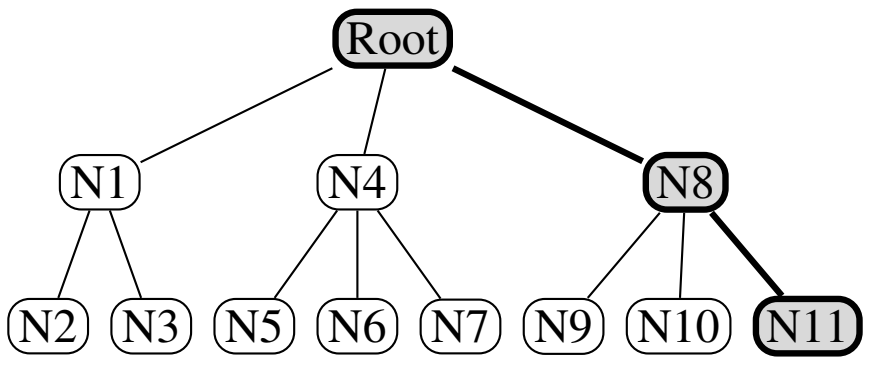

\scnode{N1}
  {Kill the lone giant rat directly north of the starting position before engaging the cluster of four, so the Knight fights one weak monster at a time.}
  {First, identify the nearest giant rat as the lone one directly north of the agent (at (9,29)), and note that the other four rats form a separate cluster off to the west/northwest (around (8,26)-(10,26)) that should not be entered yet. Then walk north across the room's open floor, one step at a time, toward that lone rat until it is standing in an adjacent tile. While closing, keep the path aimed only at the single rat --- do not swing wide toward the western cluster, so the agent never ends up adjacent to more than that one rat at a time. Once adjacent, attack it repeatedly with the wielded blessed +1 long sword until it is dead. After it dies, confirm the kill by checking that the tile no longer reads as a giant rat and that the combat message reports it being killed. Do not pursue the remaining cluster in this stage; stop once the single rat is confirmed dead.}

\scnode{N2}
  {Retreat into the one-tile-wide corridor east of the room so its walls force the remaining rats to approach one at a time, and fight them there.}
  {Recompute the giant rats' positions this turn and recognize that the four survivors form a cluster north/northwest of the agent rather than a lone monster --- i.e. that standing on the open room floor lets more than one rat occupy a tile adjacent to the agent, which is exactly what the lone-rat approach cannot prevent. Rather than trade blows while surrounded, move east one step at a time toward the single-tile-wide corridor passage that leads east out of the starting room (the passage on the agent's right, heading toward the dwarf corpse), keeping clear of the rats on the way. Stop once the agent is standing inside that corridor tile, so the corridor walls leave only one direction from which a rat can become adjacent; verify by checking the tiles around the agent that at most one rat can be next to it there. While in the chokepoint, hold position: attack whichever rat becomes adjacent, and do not step back west into the open room while more than one rat could surround the agent. Keep attacking each rat that reaches the chokepoint until the rats that come to the agent are killed, confirming each kill by the "You kill the giant rat!" message and by the tile no longer reading as a giant rat. This stage ends when the rats that reach the chokepoint have been killed from it.}

\scnode{N3}
  {Stay mobile instead of holding terrain: use open lanes to kill only the nearest rat while it is the sole adjacent enemy, and withdraw whenever a second rat closes in.}
  {First, enumerate the remaining giant rats and their tiles and confirm how many are currently adjacent to the agent, and identify which neighboring tiles are open (walkable, rat-free) lanes --- currently to the south and east. Then follow a strict attack/withdraw rule: if exactly one giant rat is adjacent, attack it with the wielded blessed +1 long sword; if two or more rats are adjacent, do not attack at all --- instead step one tile down the open south/east lane, away from the densest side of the cluster, onto a tile that is walkable, is not a hazard such as a bear trap, and is not itself adjacent to two or more rats, so the number of adjacent rats drops back to one. Alternate these two behaviors --- attack while one rat is adjacent, retreat to reopen a gap the moment two are --- always keeping an open lane behind the agent rather than backing into a dead end or a hazard, and always aiming the offense at the single nearest rat rather than swinging into the middle of the cluster. Continue this attack-and-withdraw cycle until the targeted rat is dead. Confirm the kill by checking that its tile no longer reads as a giant rat and/or the message reports it being killed, and confirm the agent is not surrounded (fewer than two rats adjacent) before treating this stage as done; do not attempt to clear the whole cluster in this stage.}

\scnode{N4}
  {Eliminate the remaining cluster of giant rats while controlling positioning so that only the current target can reach the agent.}
  {Start from wherever the agent ended up after the first rat died. Use \texttt{find\_all} to list every remaining giant rat on the level and pick the nearest one as the current target. Before closing into melee, spend a turn or two positioning so the agent stands with a wall (or the narrow east corridor at roughly (10,34)) at its back and only one open tile between the agent and the target --- the tighter the standing spot, the fewer rats can attack from at once. Step to the adjacent tile of the target and attack with the already-wielded +1 long sword. After each exchange, re-check which monsters occupy the tiles directly adjacent to the agent: if the intended target is the only adjacent monster, keep attacking it; if a second rat (or more) has moved adjacent, do not stay and trade blows with the pair --- retreat one step away along the route back toward the wall/corridor so that only one rat can follow and stay adjacent, then resume attacking that single follower. Repeat this cycle --- re-locate the nearest remaining giant rat, maneuver for single-adjacency, kill it, step back out of any multi-adjacency --- until \texttt{find\_all} reports no giant rats left anywhere on the level.}

\scnode{N5}
  {Before trading blows, stand on a verified chokepoint tile (at most one walkable neighbour), since fighting on open floor let two or three rats attack at once and killed the agent.}
  {From the agent's current position, use \texttt{find\_all} to list every remaining giant rat on the level and pick the nearest as the current target. Before closing into melee, find a genuine chokepoint standing tile: probe the tiles around the agent with \texttt{is\_walkable} and pick a walkable tile whose eight neighbors include at most one other walkable tile (a dead-end alcove, a corner nook, or the door tile at roughly (10,34) walled on both sides). Move onto that chokepoint tile first, so the agent is standing in the pinch rather than in the open room. Then let the nearest giant rat approach; because only one neighbor of the standing tile is walkable, the pack must funnel through that single opening, so at most one rat can become adjacent at a time. Once exactly one giant rat is adjacent, attack it with the +1 long sword already in hand. After each exchange, re-check how many monsters are directly adjacent: if the intended target remains the only adjacent monster, keep attacking it. If a second or further rat is somehow adjacent despite the chosen tile (meaning the tile did not actually constrain the approach), do not stay and trade blows --- relocate to a stronger chokepoint with zero or one walkable neighbor and repeat, instead of retreating in a straight line through open ground as the parent did. Continue this locate / secure-chokepoint / single-target-melee cycle until \texttt{find\_all} reports no giant rats left on the level.}

\scnode{N6}
  {Add an HP-based survival rule to the melee loop: break off at low HP, get out of contact, regenerate, and only then re-engage.}
  {Keep the parent's loop as the default behavior: query the map for all remaining giant rats, pick the nearest as the current target, step to its adjacent tile, and strike with the already-wielded +1 long sword, stepping back out whenever more than one rat is directly adjacent. Layer an HP gate on top of that loop. Before committing to another attack on any turn, read the agent's current Hitpoints and Max Hitpoints from the attributes; the maximum is 16 and a giant rat bite costs only a few points, so treat HP at or below about a third of maximum ($\leq$5 of 16) as the break-off point. The instant HP is at or below that threshold, stop attacking that turn --- do not trade another blow. Instead withdraw: each turn step directly away from the nearest adjacent rat (the direction opposite to it), re-checking adjacency and HP after every step, and keep retreating as long as any giant rat stays adjacent. Because a pursuing rat matches the agent's speed on open floor, aim the retreat at the wall/corridor neck around (10,34) so pursuers must come through single-file and the agent can actually put a tile of separation between itself and the cluster; if rats remain adjacent turn after turn despite retreating, keep moving away rather than turning to fight. Once no giant rat is adjacent, stop approaching the cluster entirely and spend turns holding position at that distance, re-reading HP each turn, until Hitpoints recover to a safe margin well above the threshold (target near the 16 maximum, and at minimum several points clear of it). Only when HP has recovered does the agent return to the parent loop --- re-locate the nearest remaining rat and re-engage single-file --- and if HP again drops to the threshold, break off and recover again. Never begin or continue a melee exchange while HP is at or below the break-off point.}

\scnode{N7}
  {Once the rats are gone, apply the same one-at-a-time melee loop to the gnome still on the level, since the task requires eliminating every monster.}
  {Start from the tile where the last giant rat died, at 8/16 HP. Instead of declaring the level clear, query the map for living monsters of a type other than the now-eliminated giant rat --- concretely a scan for 'gnome', because the gnome corpse at (10, 48) is direct evidence that gnomes are present on this level. If the scan returns no live gnome, this stage is already done. Otherwise take the nearest live gnome as the current target and close on it; while traveling, step only onto tiles the map reports as safely walkable, deliberately skirting hazardous terrain such as bear traps, since at 8/16 HP a single trap hit can be fatal. Before trading any blows, position with a wall or a corridor tile at the agent's back so that only the target gnome is adjacent --- the same single-adjacency discipline that made the rat loop work. Attack the adjacent gnome with the already-wielded +1 long sword. After each exchange, re-check which monsters are directly adjacent: if the gnome is the only adjacent monster, keep attacking it; if a second monster (gnome or otherwise) has become adjacent, retreat one step so that at most one can follow and stay adjacent, then resume attacking that single follower. Repeat this locate / travel-safely / single-adjacency / melee / disengage cycle until the map reports no live gnomes left on the level, so the non-rat monster threat is eliminated with the same loop that handled the rats.}

\scnode{N8}
  {Scout the corridor east of the room before fighting, to find other monsters and hazards such as bear traps.}
  {Starting from the agent's position at (12,29), move toward the corridor heading east around (10,33), checking each step with map.get and \texttt{map.is\_walkable(unsafe=False)} to avoid stepping onto any tile described as a trap (e.g., 'bear trap') or otherwise hazardous. Follow the corridor east and into any newly seen rooms or passages, systematically sweeping unexplored tiles by following walls and corridors while staying on safe, walkable floor. While moving, use \texttt{map.find\_all} to detect any monsters not already visible from the starting room---note their types and approximate positions. If a monster is encountered and blocks the only safe path, engage it using the proven tactic of fighting it one-on-one (retreat to a corridor or chokepoint if other monsters could join). If at any point HP drops to or below roughly half (about 8 HP) due to combat or a trap, retreat back to the starting room or another already-cleared safe tile and wait (rest) until HP regenerates above that threshold before continuing. Stop the sweep once the immediately accessible unexplored corridor and adjacent rooms have been checked, or a monster makes further progress unsafe.}

\scnode{N9}
  {Fight the rats with a westward retreat lane toward the starting area, treating the trapped eastern dead end (where the earlier run died) as off-limits.}
  {Using the completed sweep's map, hold two facts: the corridor WEST of the agent leads back through the junction (\textasciitilde{}10,35) to the starting-room floor and stairs at (12,29), while the corridor EAST beyond \textasciitilde{}(10,47) dead-ends and its tile \textasciitilde{}(10,48) is a known bear trap (with a human corpse and a whistle on it). Treat the entire eastern dead-end, and especially the trap tile, as off-limits: never step east onto it and never select an eastward move as a retreat step. Then turn and fight the giant rats that are trailing in the corridor west of the agent: strike the single adjacent rat with the wielded +1 long sword, using positioning so at most one rat can reach the agent, and after each kill use \texttt{find\_all} to confirm the monster count actually dropped, so partial progress is verified rather than assumed. Keep the westward lane open throughout --- if a rat sits between the agent and the room, kill it first or step around it so the agent is never cut off from the west. Whenever HP falls to about half ($\leq$ 8), stop attacking, move WEST (never east) along the corridor to the already-cleared room floor near the stairs at (12,29), and wait there until HP regenerates above that threshold before returning to the rats.}

\scnode{N10}
  {Before the rat fight, search the eastern dead end for a hidden door from adjacent floor, never stepping on the known bear trap, to make sure no monsters remain unseen.}
  {Treat the known bear trap (\textasciitilde{}(10,48)) as a permanent no-go: before entering any tile, check map.get(x,y) and \texttt{map.is\_walkable(x,y,unsafe=False)}, and refuse to step onto any tile whose description contains 'trap'. From the current position, move east down the corridor toward the dead end, stopping on the last safe floor tile that is adjacent to the terminal dead-end region rather than entering the bear-trapped tile, and confirming along the way that at least one tile not visible at t=0 has been visited. Before each move while heading east, check adjacency for giant rats with \texttt{find\_all('rat')} within a small radius; if a rat is orthogonally adjacent (melee range), do not continue east --- take a step back west down the corridor, and if the only westward step is itself blocked by a rat, attack that rat in melee rather than stepping onto a hazard. Once at the safe vantage next to the dead end, apply the search action several times, aimed at the terminal wall tiles, and read the message for 'You find a hidden door' or the appearance of a new passage. If a hidden door or passage is revealed, record its location and stop this segment (exploring it is a later stage); if after several search attempts nothing is found, conclude the corridor is a true dead end and stop. Throughout, if HP drops to roughly 8 or below from rat bites during the approach or the search, abandon the search, fall back west down the corridor away from the rats, and stop --- without resting while any rat is adjacent.}

\scnode{N11}
  {Hold the corridor mouth, which admits one attacker at a time, and fight the whole rat battle from there, retreating east along the lane (short of the bear trap) to recover HP.}
  {From the starting position (12,29), move east/northeast toward the single corridor-mouth tile in the room's east wall around (10,33), staying on tiles already known to be open room floor and never crossing the rat cluster, which sits to the north/west at roughly (8,26)-(10,29). Before each step into a tile not already verified this run, read its description and check its walkability with the non-hazard option, refusing any tile described as a trap or hazard, so the agent does not step onto a hidden bear trap; the rats are west/north of the agent while the doorway is east, so the move itself should not require entering their squares. Once at the mouth, confirm the lane east of it is one tile wide and identify the known bear trap and corpse at the far terminal end near (10,48), treating that tile as a hard boundary that is never entered and not even used as a step. Then stand at the mouth (or one tile east into the lane) and let the giant rats come: each turn, attack the single adjacent rat with the wielded +1 long sword, and because the lane is a single tile wide, only one rat can occupy a tile adjacent to the agent at a time. If a second rat reaches and occupies a tile next to the agent (or its HP drops to about half, roughly 8, from bites), step one tile east down the lane to break melee, checking that next lane tile for traps before entering and never advancing past the safe limit short of the (10,48) bear trap; the pursuing rats must now string out into the lane, restoring the one-on-one condition. Only wait to regenerate HP when no rat is adjacent; never rest while a rat is next to the agent and never back west into the open room while two or more rats are near, since that is the exact situation that produced the parent run's death.}

\subsection{Corridor-R3}\label{app:tree:CorridorR3}

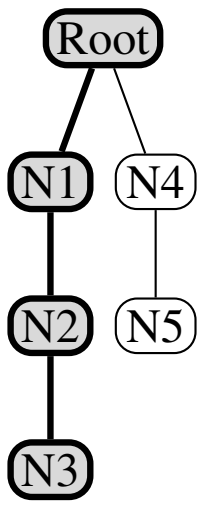
\begin{figure}[h]
\centering
\begin{forest}
scntree
[Root,best
  [N1,best
    [N2,best
      [N3,best]
    ]
  ]
  [N4
    [N5]
  ]
]
\end{forest}
\caption{Scenario tree of a successful run on Corridor-R3 (task: locate and reach the down staircase). Shaded nodes with bold edges mark the path to the best-performing scenario (N3).}
\label{fig:tree:CorridorR3}
\end{figure}

\scnode{N1}
  {Leave the closed-off starting room and explore the connected corridors and rooms until the down staircase is located.}
  {Start by reading the agent's own position from attributes, then inspect the four orthogonal neighbor tiles and, if none are open, walk the room's perimeter with get()/\texttt{is\_walkable()} to find the doorway or gap in the wall. Move tile-by-tile toward that opening using \texttt{direction\_to\_string}, stepping out into the corridor beyond and confirming the agent is now on a walkable tile outside the starting room's walls. Once outside, repeatedly call \texttt{find\_all()} with whole-word queries like 'staircase' over a generous radius to check whether the down staircase is already within view. While no staircase is in range, expand exploration outward: move in straight runs down corridors to their ends, and at each junction or newly entered room pick an unexplored branch, favoring directions that lead away from corridors and dead ends already traversed, until a down-staircase tile is detected. Finish this stage by moving the agent onto a walkable tile immediately adjacent to the detected down staircase, without yet stepping onto the staircase tile itself.}

\scnode{N2}
  {Fix stair detection (stairs appear as ``stairs'', not ``staircase'') and remove the boulder blocking the west corridor, so exploration can continue to the down staircase.}
  {First verify stair recognition: while near the known up stair (the tile the agent starts on, described as 'stairs up'), run \texttt{find\_all} with the whole-word phrase 'stairs' over a generous radius and confirm it matches that tile, establishing that the phrase family 'stairs' (not 'staircase') is what the map uses for stair tiles. At every subsequent position re-run that 'stairs' query, and classify a match as the down staircase only when its description indicates a descent (e.g. contains 'down'), so the already-recorded up stair is never mistaken for the target. While no descending stair is in range, resume outward exploration from the current spot, moving in straight corridor runs and picking unexplored branches at junctions. The reachable area is capped at about 26 tiles because a boulder sits at the west end of the corridor west of the starting room; when exploration reaches that dead end, walk to the walkable tile adjacent to the boulder and push it by moving into it westward, clearing the corridor so travel can continue. If the boulder will not move after a couple of attempts, treat the wall tiles immediately abutting it as the one plausible hidden continuation and perform a single bounded secret-door search there, rather than a full-level sweep. Once the corridor is clear, press the outward exploration into the newly opened area, again re-querying 'stairs' after each move, until a descending-stair tile is detected. Finally, move the agent onto the walkable tile immediately adjacent to that down staircase, without stepping onto the stair tile itself. Throughout, never fall back to repeated 'open door' commands or whole-level secret-door sweeps when a move is blocked.}

\scnode{N3}
  {Instead of declaring exploration finished at the boulder, push it west to reopen the corridor, breaking the loop of secret-door searching and repeated door-opening.}
  {When outward exploration reaches the west dead-end of the corridor (the walkable tile immediately east of the boulder at (7,66), where the policy currently reports 'exploration exhausted'), treat that adjacent boulder as the barrier and suppress every fallback: do not run a whole-level 34-wall secret-door sweep and do not issue any 'open door' command. Instead, confirm the agent is standing on the walkable tile directly east of the boulder so the boulder is the tile immediately to the west, then issue a single westward movement directly into the boulder tile; in this game pushing a boulder is done exactly by moving into it in a cardinal direction. Inspect the resulting message/tile change to confirm the push succeeded --- the boulder should now occupy the tile one further west and the agent should be standing on the tile the boulder just vacated. Step onto each newly vacated tile and re-run the whole-word 'stairs' query to check whether a descending stair has come into range, and repeat the westward push a bounded number of times (only a few attempts), since the knowledge warns a boulder becomes immovable after enough pushes. If the boulder genuinely will not move after that small bounded number of attempts, treat only the wall tiles directly abutting the boulder as the single plausible hidden continuation and perform one short secret-door search there. In no case re-enter the exhausted scan or the repeated 'open door' loop when a move is blocked.}

\scnode{N4}
  {Find the starting room's actual exit and open it the right way, using the carried lock pick on the locked door instead of repeatedly issuing the open command.}
  {Query the tiles forming the room's perimeter (the wall ring around the agent's position) with the map interface and look for the one described as a door or doorway rather than as plain wall --- this is the room's opening, and scanning each perimeter tile this way is what replaces the ineffective blind wall-searching. Once the door tile is found, read its state: whether it is open, closed, or locked (an open-door description versus a closed/locked one, or a message confirming locked). If it is closed but not locked, issue a single open action on it. If it is locked or the open attempt has no effect, do not retry open --- instead select the carried lock pick (inventory item 'e', the uncursed lock pick) and use it to pick the door, falling back to a single kick only if the lock pick is somehow unusable. After the door opens, step onto and through that tile to move out of the starting room into the adjacent corridor, confirming the agent is no longer inside the sealed room. If the perimeter scan turns up no door/doorway tile at all, re-examine the wall ring for a possible hidden opening rather than treating the absence as a dead end, but keep this to a targeted check rather than an exhaustive search.}

\scnode{N5}
  {Once out of the room, explore unvisited parts of the level without looping until the down staircase is located.}
  {Begin from the corridor tile just outside the starting room's door --- the tile the parent scenario ended on --- and treat that tile plus everything already seen as visited. Each step, look at the walkable tiles adjacent to the current position and move into one that has not been visited yet (an untried corridor branch or a newly-adjacent tile), and never step straight back into the tile just left. Keep the set of visited tiles growing: if the agent's recent moves have revealed no new tile, stop bouncing between the same few corridor tiles and instead backtrack along the corridor to the nearest junction that still has an unvisited branch, then take that branch; do not fall back on exhaustive wall/secret-door searching, which only helps when there is a high-probability hidden exit. While moving, periodically query the map interface for tiles whose description matches a staircase (whole words such as 'staircase' or 'down'), so that as soon as the down staircase enters view its coordinates are recorded and it becomes the exploration target. When a corridor is blocked by a closed or locked door, read the door's state and open it with the method already established for the starting room --- a single open on a closed unlocked door, the carried lock pick on a locked one --- entering through the doorway with a cardinal move rather than a diagonal; when a boulder blocks a corridor, push it rather than treating the passage as a dead end. Continue this until the down staircase has been located and its position recorded.}

\subsection{Quest-Easy}\label{app:tree:QuestEasy}

\begin{figure}[h]
\centering
\begin{forest}
scntree
[Root,best
  [N1]
  [N2]
  [N3]
  [N4,best
    [N5,best
      [N6,best
        [N7,best]
      ]
    ]
    [N8]
  ]
]
\end{forest}
\caption{Scenario tree of a successful run on Quest-Easy (task: cross the lava barrier and descend the staircase). Shaded nodes with bold edges mark the path to the best-performing scenario (N7).}
\label{fig:tree:QuestEasy}
\end{figure}
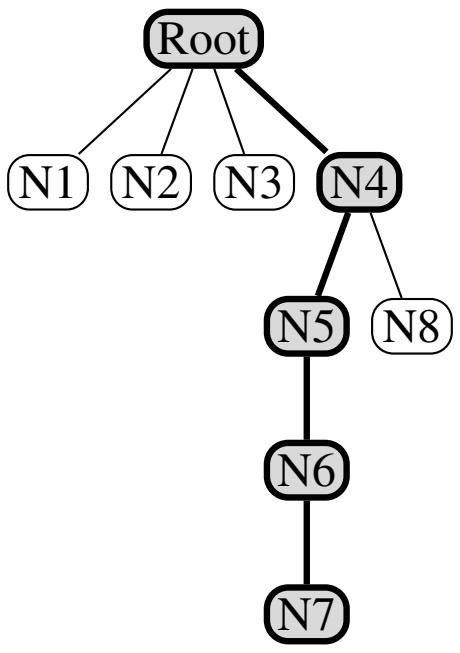

\scnode{N1}
  {Walk to the visible down staircase to the east, detouring north or south around the lava band that blocks the direct route.}
  {Locate the down-stairs tile with \texttt{find\_all} by searching for 'stairs'/'staircase', confirming it is the eastern staircase about 24 tiles east and 1 tile south of the agent's current position. Then identify the hazard: query tiles along the eastward line (or use \texttt{find\_all} for 'lava') to note the lava row spanning roughly x=8..12 at y=30 that blocks a straight eastward walk from the agent's row. Choose a detour: before reaching that lava band, shift north (toward x<8) or south (toward x>12) to whichever side offers a walkable crossing, verify each candidate tile with \texttt{is\_walkable}, cross the lava's latitude at that offset, then resume heading east toward the stairs' y-coordinate. Re-check walkability on every step and never step onto a lava tile. Treat the newt at (9,29) as a minor obstacle only: if it stands on the chosen path, step around it when a walkable tile is available, and only if it directly blocks a one-tile corridor, kill it with the wielded +1 long sword rather than chasing it. Keep re-locating the down-stairs each turn and pressing eastward (adjusting north/south as needed) until the agent is standing on the down-stairs tile.}

\scnode{N2}
  {Move sideways along the short lava wall until its end is rounded and a lava-free path east opens, stopping at that crossing point.}
  {Read the agent's own position and confirm the down-stairs are to the east (larger east-west coordinate), with lava occupying the tiles directly east along the agent's current north-south column. Recognize this lava is a finite segment --- a handful of tiles wide along one north-south span at a single east-west line --- so it cannot be crossed and must be flanked, and waiting in place is never an option. Inspect the tiles one step north and one step south of the agent to see which lateral direction stays walkable and leads toward the nearest end of the lava segment, and choose that direction. Step one tile at a time in the chosen lateral direction, staying on walkable tiles; if the next tile in the chosen direction is not walkable, immediately try the opposite lateral direction instead, and keep moving --- never remain on the same tile while blocked. After each lateral step, check whether the agent's current north-south position is now outside the lava segment's span and whether the tile immediately east is walkable, i.e. whether a lava-free eastward route now exists at this row. Stop as soon as the agent stands on such a tile: it has rounded the wall and opened the eastward path toward the stairs.}

\scnode{N3}
  {The lava fills the width of the room, so search its other walls for a non-lava exit and step out through it.}
  {Treat the lava at (8,30)-(12,30) as an impassable wall and stop trying to walk east through it. From the current position (9,26), survey the boundary of the starting room tile by tile, checking the north, south, and west walls as well as the east edge that flanks the lava, and identify the first boundary neighbor that is walkable and is not lava. Move to that opening and step through it into the adjacent corridor, leaving the starting room's band, taking care never to set foot on a lava tile. Stop as soon as the agent is standing in a walkable tile outside the starting room, confirming that a non-lava way out exists.}

\scnode{N4}
  {Since walking cannot get past the lava wall, zap the carried unidentified wand into the lava and observe its effect (e.g., freezing, digging, or teleportation).}
  {The agent is at (9,26), the lava wall spans rows 8-12 at column 30, and the down-stairs lies beyond at (10,50). First make the lava's western edge reachable: the newt sitting at (9,29) is directly west of a lava tile on the direct line, so engage and kill it with the already-wielded +1 long sword (a level-1 newt is trivial), or, if that is slower, step to a different walkable tile that sits immediately west of any lava tile in the wall --- e.g. (8,29), (10,29), (11,29), or (12,29). Once the agent is standing on a walkable tile directly adjacent (west) to a lava tile, aim the steel wand eastward into the lava and zap it. Then read the resulting message and inspect the targeted lava tile to determine what the wand actually did: whether it froze/turned the lava solid, dug or otherwise altered terrain, teleported or displaced the agent, or produced 'nothing happens'. The stage ends the moment the wand has been fired at the lava and its effect is observable --- no crossing or descent is attempted yet.}

\scnode{N5}
  {The wand turned out to be a wand of cold that solidified a lava tile; kill the rat sitting on the new crossing and step through to the east side of the wall.}
  {The agent is standing at (9,29), directly west of the now-solidified gap at (9,30); beyond the wall the route continues east toward the down-stairs at (10,50). First deal with the sewer rat occupying (9,30): engage it with the already-wielded +1 long sword and attack until it is dead (a single 1st-level rat is trivial for the agent's 16 HP and AC 3). If the rat steps off the breach tile on its own, no attack is needed. Once (9,30) is clear, move east onto the solidified tile (9,30) and then take one more east step to a walkable tile on the east side (e.g. (9,31)) so the agent is standing past the wall rather than perched on the single breach tile. Do not yet try to reach the down-stairs or fight the kobold zombie further east --- this stage ends the moment the agent has crossed to the east side of the lava wall.}

\scnode{N6}
  {From the east side of the lava wall, move along the corridor to the down staircase, killing the jackals that block the way.}
  {From (9,31), first locate the down-stairs: query the map for the stairs-down tile (it is not visible in the current view) to confirm its position, so the agent heads toward the real target instead of a guessed coordinate. Then move east along the walkable corridor (roughly row 9-10) one tile at a time. The jackals at (9,38) and (10,39) occupy the corridor and block a straight eastward path; engage the nearest blocking jackal with the already-wielded +1 long sword and attack until it is dead, then continue east. If a jackal steps off the corridor tile on its own or an adjacent walkable tile is open around it, simply step around it instead of waiting or fighting. Keep advancing east toward the located down-stairs tile until the agent is standing on it or on a walkable tile directly adjacent to it. Do not step onto the stairs and descend yet --- that is the next stage.}

\scnode{N7}
  {Standing next to the down staircase, step onto it and descend to the next dungeon level.}
  {From (10,49), step east onto the down-stairs tile at (10,50). Before that step, confirm the down-stairs tile is free of any monster: the grid bug last seen near (10,48) (and any other entity) must not be occupying (10,50), since a monster on the stairs would block the descent --- if one is sitting on the stairs tile, engage it with the already-wielded +1 long sword and attack until it is dead or steps off, rather than waiting. Once the agent is standing on the down-stairs tile (10,50), issue the descend command (the '$>$'-style descend action) and read the resulting message to confirm the descent occurred. This stage ends the moment the agent has descended --- no further movement, combat, or exploration on the new level is attempted yet.}

\scnode{N8}
  {With the lava crossed, advance along the east corridor to the down staircase, killing the kobold zombie that blocks it.}
  {Starting from the east side of the solidified breach (around (9,30)-(9,31)) on dungeon level 1, move east along the walkable corridor toward the down-stairs at (10,50), recomputing the walkable path each turn and staying off any remaining lava (the surviving lava tiles (8,30), (10,30), (11,30), (12,30) are all west of the breach and are not on the eastward route). If the kobold zombie ahead in the corridor (last seen around (9,35)-(10,36)) blocks the way, engage it with the already-wielded +1 long sword and keep attacking until it is dead, then continue east. Keep advancing east/northeast through the corridor until the agent is standing on or immediately adjacent to the down-stairs at (10,50). The stage ends the moment the agent reaches the stairs; no descent is attempted yet.}

\subsection{WoD}\label{app:tree:Troll}

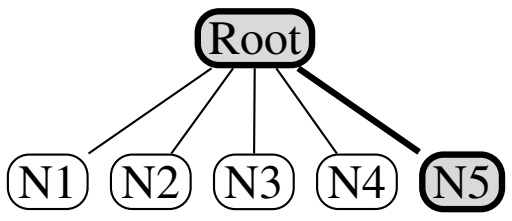
\begin{figure}[h]
\centering
\begin{forest}
scntree
[Root,best
  [N1]
  [N2]
  [N3]
  [N4]
  [N5,best]
]
\end{forest}
\caption{Scenario tree of a successful run on WoD (task: kill the troll). Shaded nodes with bold edges mark the path to the best-performing scenario (N5).}
\label{fig:tree:Troll}
\end{figure}

\scnode{N1}
  {Attack the troll from range with the +2 darts from lava-free ground, since the fragile level-1 Tourist would likely die in melee.}
  {Query \texttt{map\_interface} for the troll's current tile to confirm its position (initially (12, 33)) and re-check that position every turn, since the troll can move toward the agent. Keep the agent on walkable non-lava tiles at all times: the troll sits in a narrow band bounded by lava at (12, 30) and the (9, 30-46)/(13, 30-46) columns, so never step onto a lava tile while repositioning or retreating. From a clear position along the open corridor between the agent (11, 43) and the troll, throw a +2 dart in the direction of the troll's tile, one throw per turn, re-querying the troll's tile before each throw and re-aiming at its new tile if it has moved. Continue throwing at the troll until the game message confirms it is dead, or until the troll reaches a tile adjacent to the agent, in which case the agent first steps to a walkable, non-lava tile that increases its distance from the troll and then resumes throwing, rather than staying in melee.}

\scnode{N2}
  {Pick up the unidentified jeweled wand next to the agent and zap it in a safe direction to learn what it does, staying out of the troll's reach.}
  {From the current position at (11,43), step onto the jeweled wand tile at (11,42) (one step north, adjacent) and pick the wand up so it is added to inventory. With the jeweled wand in inventory, determine what it is: since it is unidentified, probe it by zapping it in a safe direction that does not point toward the troll at (12,33), and read the game message that reports the effect, so its type and behavior are known. Keep the troll at a distance throughout this segment --- do not advance toward (12,33) or let the troll close while the wand is being retrieved and tested, so that the agent learns what the wand does without being exposed to a melee hit or a death-ray zap.}

\scnode{N3}
  {Blind the troll with the camera flash (or the cream pie as a backup) from a non-adjacent tile, so it cannot aim a wand of death ray and fights less accurately.}
  {From (11,43) with the troll at (12,33) roughly ten tiles west and one south, move west along the lava-free floor between the x=9 and x=13 lava columns, closing only until the troll is within the expensive camera's flash range. Stop at least two tiles short of the troll's tile so it cannot melee the agent. Then apply the expensive camera and aim it directly at the troll's tile so its flash blinds the troll. Read the resulting game message to confirm the troll is blinded --- a blinded troll cannot aim a death-ray wand and swings much less accurately. If the camera flash does not blind the troll, throw the uncursed cream pie at it from the same non-adjacent range as a backup blinding attack. If neither blinding attempt works, withdraw west down the corridor rather than remain in the troll's line of fire. Never step onto a lava tile or into a tile adjacent to the troll.}

\scnode{N4}
  {Wear the troll down with darts while kiting, keeping out of melee and off its firing line, and drink extra-healing potions at low HP.}
  {From the current position (11,43), first confirm the agent is standing on solid, non-lava ground and that the troll at (12,33) is at least about five tiles away; if not, spend turns stepping along the solid walkway away from the troll, never entering a lava tile, until that separation is restored. With the +2 darts already at the ready, throw one dart at the troll on any turn in which the troll is not on a tile orthogonally or diagonally adjacent to the agent. Immediately after each throw, move one or more steps away from the troll along solid non-lava ground to reopen the gap to roughly five or more tiles; this both keeps the troll out of melee range and pulls the agent off the straight line the troll would need to aim a wand, so a death ray cannot connect. If the troll ever closes to an adjacent tile before the agent's turn, do not attack from that adjacency (a troll in melee will kill a 10-HP character) --- spend that turn disengaging to solid, non-adjacent ground instead, and only resume throwing once the standoff is re-established. Track Hitpoints: if a hit lands and HP falls to 4 or lower, quaff one of the two uncursed potions of extra healing before continuing the throw-and-retreat loop. Keep repeating the throw, reposition, re-check-distance, and re-check-HP cycle until the message reports the troll is dead, confirming lava tiles were never stepped on at any point.}

\scnode{N5}
  {Pick up the pine wand one step away (possibly a wand of death) and zap it at the troll from a safe, non-adjacent tile, learning what the wand does at the same time.}
  {Move onto the tile one step north at (11,42) and pick up the pine wand so it is in the agent's inventory and can be zapped. Then move to a firing position that keeps the fragile Tourist safe: at least two tiles (not adjacent) from the troll at (12,33) so a blinded-or-not troll cannot melee, and on a clear straight line to the troll so the wand's beam is not blocked by intervening lava or wall tiles, staying off the lava tiles that border the corridor. From that position, apply the pine wand aiming the zap along the straight direction toward the troll (roughly west from the agent's start area), so the beam is directed at the monster. Immediately read the resulting game message to learn what the wand actually does --- whether it kills the troll outright (e.g. a death ray), merely damages it, teleports it away, or has no effect on it --- recording that result as the factual basis for whatever damage step comes next.}

\clearpage

\subsection{KeyRoom}\label{app:tree:KeyRoom}

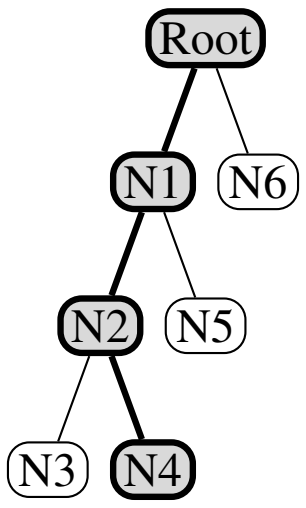
\begin{figure}[h]
\centering
\begin{forest}
scntree
[Root,best
  [N1,best
    [N2,best
      [N3]
      [N4,best]
    ]
    [N5]
  ]
  [N6]
]
\end{forest}
\caption{Scenario tree of a successful run on KeyRoom (task: find the key, get past the locked door, and descend the staircase). Shaded nodes with bold edges mark the path to the best-performing scenario (N4).}
\label{fig:tree:KeyRoom}
\end{figure}

\scnode{N1}
  {Walk down the south corridor and pick up the key visible on its floor, which also reveals more of the map.}
  {From the starting position (6, 36), walk south step by step along the open corridor (increasing x while keeping y = 36) rather than wandering into unexplored side tiles, so the agent stays on the known-walkable path. Before each step, confirm the target tile is walkable; if the corridor is blocked or the tile is not passable, stop and treat the corridor as a dead end rather than forcing through. Continue south until reaching the tile the map legend marks as 'key' at (15, 36). When the agent is standing on that tile and the game presents the item (via the message text or a pickup prompt/choices), take the key. This single southward sweep is the stage: it collects the key and extends explored map southward.}

\scnode{N2}
  {With the key in hand and the starting room explored, open the room's only remaining closed door to reach the unexplored area beyond.}
  {From wherever the agent currently stands inside the fully-mapped starting room, walk tile-by-tile to the closed vertical door at (9,39), staying on tiles confirmed walkable. Critically, avoid the two-tile oscillation that dominated the parent run: never step back onto the tile the agent just came from in the immediately preceding move, and prefer moving toward (9,39) over any candidate that would revisit recent tiles. Because the room interior is open floor, this is a straightforward approach; if a monster or item blocks the path, route around it rather than stopping. On arriving at the door tile, open the closed door (walking into it is the standard way to open a closed door), which reveals the tile(s) beyond and reports the result in the message. If the door merely opens, that is the success of this stage --- the newly revealed area becomes the target for the next stage. If the door is locked and does not open, note that as the outcome to build on.}

\scnode{N3}
  {Unlock the locked door by applying the lock pick and actually selecting it at the item prompt, rather than cancelling the prompt and stalling.}
  {From wherever the agent stands, make sure it is on a tile orthogonally adjacent (not diagonal) to the locked door at (7,39) --- move orthogonally toward it if needed, never diagonally into the doorway. Issue the apply / use-tool action targeting the lock pick rather than a bare walk into the door, since walking into a locked door can never open it. When the game presents the inventory-selection prompt asking which item to use, select the uncursed lock pick the agent is carrying (item 'e'); if the agent happens to be carrying a key such as The Master Key of Thievery, applying that to the door is the equivalent alternative. Read the message the game returns after the selection: a lock-picking success is a message indicating the lock turns or the door unlatches/opens, and a failure is a message like the pick slipping --- either way the outcome must be taken from that message, not assumed. Throughout, guard against the parent's stall: if an action produces no state change (the same message and the same position as the immediately preceding step, e.g. 'Never mind.' or a repeated 'This door is locked.'), stop repeating it and switch to the lock-pick selection path instead of re-issuing the same bare action indefinitely. The stage succeeds once the door is unlocked/opened and the tiles beyond it are revealed.}

\scnode{N4}
  {Try the other unlocking tool, the Master Key of Thievery, on the locked door, recording the result without stalling.}
  {The parent stage got the agent up against the locked door at (7,39) but could not get through, and the lock-pick approach is already covered by a sibling branch. This stage instead tries the agent's other unlocking tool --- The Master Key of Thievery --- on that same door. First, from wherever the agent stands, walk tile-by-tile while staying only on tiles confirmed walkable until it occupies a tile orthogonally adjacent to the door at (7,39); never attempt to enter a doorway diagonally. Confirm the tile is the locked door by the message 'This door is locked.'. Then consult the inventory list to locate The Master Key of Thievery and note the letter it occupies; if the key is not actually carried, record that it must be retrieved before this attempt and do not issue an apply. With the key confirmed in hand, trigger the apply/use-tool action and, when the game presents the item-selection prompt, answer it with the key's inventory letter so the attempt actually executes instead of cancelling with 'Never mind.'. Read the resulting message: if the door unlocks or swings open, the area beyond is revealed and that is this stage's success; if the door remains locked or the action again cancels, record that outcome and stop rather than repeating the same no-progress action.}

\scnode{N5}
  {Explore the whole starting room without backtracking, fixing the loop that trapped the agent after the pickup and confirming the room's walls, up staircase, and single door.}
  {Starting from the open floor tile the agent occupies after collecting the key inside the starting room, switch from steering toward a fixed compass target to a single consistent sweep rule: at each step, prefer an adjacent walkable floor tile that has not been stood on yet, choosing the continuation that keeps the agent moving along the wall or in the same general heading. Never step back onto the tile the agent just came from while at least one unvisited walkable neighbor still exists. Hug the room's perimeter where possible, since doors and staircases sit on the walls, then fill in the interior tiles. Continue the pass until every walkable floor tile reachable from the start inside the room has been visited at least once, or until a new feature (a down staircase, another door, an item, or a monster) enters view; when that happens, stop the sweep and record that feature's location as the next lead. Do not open the door, descend, or fight anything during this stage --- the sole goal is dependable coverage.}

\scnode{N6}
  {Open the locked door near the start by applying the lock pick and selecting it when the game asks for an item.}
  {Move from the current position to a tile orthogonally adjacent to the closed/locked door at (9,39), using only north/south/east/west steps because diagonal movement into a doorway is not possible. Then apply the lock pick: trigger the apply action and, when the inventory selection prompt appears asking which item to apply, select the uncursed lock pick (the 'e' entry) rather than confirming a default, since the bare apply sequence does not handle this prompt. When the game then asks for a direction, aim the lock pick at the door and attempt to pick its lock. If the door still reports locked, repeat the apply-and-select sequence and target the door again. Once the door opens, treat the doorway as now passable for future movement.}

\clearpage

\section{Example Discovered Programs}
\label{app:programs}
We list some of the complete programs discovered by \ours{}. Each was selected as the best program of its run and is evaluated on held-out seeds as described in Section~\ref{sec:experimental-setup}. The programs implement general strategies---parsing the observation, locating objects, and switching between behavioral stages---rather than seed-specific action sequences.

\subsection{\textsc{Wand-of-Death-Hard}}
\begin{lstlisting}[style=codestyle]
def _find_troll(map_interface, ax, ay):
    try:
        tiles = map_interface.find_all(['troll'], pinpoint=(ax, ay), radius=30)
    except Exception as e:
        print(f"DBG find_troll err {e}")
        return None
    return tiles[0] if tiles else None


def _find_wand_tile(map_interface, ax, ay):
    try:
        tiles = map_interface.find_all(['wand'], pinpoint=(ax, ay), radius=30)
    except Exception as e:
        print(f"DBG find_wand err {e}")
        return None
    return tiles[0] if tiles else None


def _inv_wand(inventory):
    for it in inventory:
        if 'wand' in str(it.get('name', '')).lower():
            return it
    return None


def _pick_wand_choice(choices):
    for name, letter in choices.items():
        if 'wand' in str(name).lower():
            return letter
    return None


def policy(state, memory):
    attributes = state['attributes']
    map_interface = state['map_interface']
    message = state.get('message') or ""
    msg = message.lower()
    inventory = state.get('inventory') or []
    choices = state.get('choices') or {}
    ax, ay = attributes['x_position'], attributes['y_position']

    wand = _inv_wand(inventory)
    phase = memory.get('phase', 'seek')

    troll = _find_troll(map_interface, ax, ay)
    wand_tile = _find_wand_tile(map_interface, ax, ay)
    if wand_tile is not None:
        memory['wand_tile'] = list(wand_tile)
    wt = memory.get('wand_tile')
    sees_wand_here = ('see here' in msg and 'wand' in msg)
    on_wand = (wt is not None and [ax, ay] == list(wt)) or sees_wand_here

    print(f"DBG phase={phase} pos=({ax},{ay}) hp={attributes.get('Hitpoints')} "
          f"troll={troll} wtile={wand_tile} wt_mem={wt} on_wand={on_wand} "
          f"iw={wand['name'] if wand else None} ch={list(choices.keys())[:3]} "
          f"msg={message[:40]!r}")

    # ---------- Phase 1: reach the wand tile ----------
    if phase == 'seek':
        if wand is not None:
            print("DBG seek->zap: wand already in inventory")
            memory['phase'] = 'zap'
        elif on_wand:
            print("DBG seek->get: on/at wand tile (mem or 'see here')")
            memory['phase'] = 'get'
        elif wt is not None:
            dx, dy = wt[0] - ax, wt[1] - ay
            d = map_interface.direction_to_string((dx, dy))
            print(f"DBG seek: move {d} toward wand ({wt[0]},{wt[1]}) delta=({dx},{dy})")
            return f"move {d}"
        else:
            print("DBG seek: no wand tile visible, none held -> Done")
            return "Done"

    phase = memory.get('phase', phase)

    # ---------- Phase 2: pick up the wand ----------
    if phase == 'get':
        if wand is not None:
            print(f"DBG get->zap: acquired '{wand['name']}'")
            memory['phase'] = 'zap'
        elif choices:
            pick = _pick_wand_choice(choices)
            if pick is None:
                pick = list(choices.values())[0]
            print(f"DBG get: choose {pick} of {list(choices.items())[:4]}")
            return pick
        else:
            tries = memory.get('pickup_tries', 0) + 1
            memory['pickup_tries'] = tries
            if tries > 4:
                print(f"DBG get: pickup failed after {tries} tries -> Done")
                return "Done"
            print(f"DBG get: 'pick up things' try {tries}")
            return "pick up things"

    phase = memory.get('phase', phase)

    # ---------- Phase 3: zap the wand at the troll ----------
    if phase == 'zap':
        if troll is None:
            print("DBG zap: no troll visible -> Done")
            return "Done"
        if wand is None:
            print("DBG zap: wand no longer in inventory -> Done")
            return "Done"

        tx, ty = troll
        dx, dy = tx - ax, ty - ay
        aligned = (dx == 0) or (dy == 0) or (abs(dx) == abs(dy))

        # "What do you want to zap?" inventory-selection prompt.
        # NOTE: the state's `choices` can be EMPTY here even though the env
        # still expects an inventory letter, so fall back to the wand's own
        # inventory 'letter' (this is the failure that ended the prior episode).
        selecting = memory.get('await_wand_select') or ('zap' in msg and 'want to' in msg)
        if selecting:
            pick = _pick_wand_choice(choices)
            if pick is None and wand is not None:
                pick = wand.get('letter')
            if pick is None:
                print(f"DBG zap: at zap prompt but no wand/choice "
                      f"(ch={list(choices.keys())[:4]} wand={wand}) -> cancel")
                memory['await_wand_select'] = False
                return "cancel"
            memory['await_wand_select'] = False
            memory['await_dir'] = True
            print(f"DBG zap: zap-prompt -> choose '{pick}' "
                  f"(ch={list(choices.keys())[:3]} wand={wand['name'] if wand else None})")
            return pick

        # nudge onto a straight 8-direction line so the beam can actually reach
        # the troll (row 12 is the open lane; row 11 is walled at y=36)
        nudges = memory.get('nudges', 0)
        if not aligned and nudges < 8:
            if abs(dx) <= abs(dy):
                sdx, sdy = (1 if dx > 0 else -1), 0
            else:
                sdx, sdy = 0, (1 if dy > 0 else -1)
            nx, ny = ax + sdx, ay + sdy
            if map_interface.is_walkable(nx, ny):
                memory['nudges'] = nudges + 1
                d = map_interface.direction_to_string((sdx, sdy))
                print(f"DBG zap-align: dxy=({dx},{dy}) unaligned, nudge {d}->({nx},{ny}) n#{nudges+1}")
                return f"move {d}"
            print(f"DBG zap-align: nudge ({nx},{ny}) blocked, fire anyway dxy=({dx},{dy})")

        # direction prompt
        if 'direction' in msg or memory.get('await_dir'):
            d = map_interface.direction_to_string((dx, dy))
            memory['await_dir'] = False
            zc = memory.get('zap_count', 0) + 1
            memory['zap_count'] = zc
            print(f"DBG zap: fire {d} at troll({tx},{ty}) delta=({dx},{dy}) zap#{zc} aligned={aligned}")
            return d

        zc = memory.get('zap_count', 0)
        if zc >= 20:
            print(f"DBG zap: zap cap {zc} reached -> Done")
            return "Done"
        print(f"DBG zap: issue 'zap wand' (prior zaps={zc} aligned={aligned})")
        memory['await_wand_select'] = True
        return "zap wand"

    print(f"DBG: unknown phase '{phase}' -> Done")
    return "Done"
\end{lstlisting}

\subsection{\textsc{Quest-Easy}}
\begin{lstlisting}[style=codestyle]
from collections import deque


_ADJ = ((-1, -1), (-1, 0), (-1, 1), (0, -1), (0, 1), (1, -1), (1, 0), (1, 1))

# Words that identify a tile as *terrain* rather than a creature. A blocked
# neighbor whose description contains none of these is treated as a monster.
_TERRAIN_WORDS = (
    "wall", "lava", "stone", "floor", "stair", "door", "fountain", "sink",
    "altar", "grave", "trapdoor", "trap", "ice", "water", "pool", "tree",
    "cloud", "grass", "corridor", "room", "unexplored", "dark", "solid",
    "rock", "moat", "drawbridge", "throne", "statue", "well", "web", "grate",
    "rubble", "opulent", "ground", "snow", "sand",
)


def _looks_like_monster(desc):
    """Heuristic: is this tile description a creature (not terrain/empty)?"""
    low = (desc or "").lower().strip()
    if not low:
        return False
    return not any(w in low for w in _TERRAIN_WORDS)


def _top_move(direction):
    """Wrap a bare direction into a valid *top-level* movement command.

    The environment only accepts a bare direction while a direction prompt is
    active; at the top level movement must be 'move <direction>'. Returning the
    bare direction caused 'Improper action ... Expected a top_level_action'.
    """
    if direction is None:
        return None
    if direction.startswith("move ") or direction in ("current position",):
        return direction
    cmd = "move " + direction
    print(f"GUARD: bare direction {direction!r} wrapped to top-level {cmd!r}")
    return cmd


def _bfs_step_toward(map_interface, start, goal, max_nodes=800):
    """Bare direction for the first step from start toward goal (best-effort).

    The goal need NOT be walkable/known: BFS expands the reachable walkable
    region and heads to the reachable tile nearest (Manhattan) to the goal, so
    an unexplored target still yields a step that explores toward it.
    """
    sx, sy = start
    gx, gy = goal
    if start == goal:
        return None
    seen = {start: None}
    q = deque([start])
    best = start
    best_d = abs(sx - gx) + abs(sy - gy)
    visited = 0
    while q:
        cx, cy = q.popleft()
        d = abs(cx - gx) + abs(cy - gy)
        if d < best_d:
            best_d = d
            best = (cx, cy)
        if (cx, cy) == (gx, gy):
            best = (gx, gy)
            break
        for dx in (-1, 0, 1):
            for dy in (-1, 0, 1):
                if dx == 0 and dy == 0:
                    continue
                nx, ny = cx + dx, cy + dy
                if (nx, ny) in seen:
                    continue
                if not map_interface.is_walkable(nx, ny):
                    continue
                seen[(nx, ny)] = (cx, cy)
                q.append((nx, ny))
                visited += 1
        if visited > max_nodes:
            break
    if best == start:
        return None
    node = best
    while seen.get(node) != start:
        parent = seen.get(node)
        if parent is None:
            return None
        node = parent
    return map_interface.direction_to_string((node[0] - sx, node[1] - sy))


def _monster_aware_step(map_interface, ax, ay, target, recent):
    """Pick the best Stage-2 move when BFS could not get closer.

    Returns (bare_direction_or_None, note). Priority:
      1. If a monster blocks the route (a non-walkable neighbor whose
         description is a creature) no farther than the best walkable
         neighbor, attack it by moving into it (per the scenario's
         'attack the monster on the route, don't bounce' instruction).
      2. Otherwise step onto the walkable neighbor closest to the target,
         lightly penalising recently visited tiles to damp oscillation.
    """
    tx, ty = target
    neigh = []
    for dx, dy in _ADJ:
        nx, ny = ax + dx, ay + dy
        d = abs(nx - tx) + abs(ny - ty)
        walk = map_interface.is_walkable(nx, ny)
        pen = 1 if (nx, ny) in recent else 0
        neigh.append((d, pen, -dy, -dx, walk, nx, ny))
    neigh.sort()

    best_walk_d = None
    for d, pen, ndy, ndx, walk, nx, ny in neigh:
        if walk:
            best_walk_d = d
            break

    monster_best = None
    for d, pen, ndy, ndx, walk, nx, ny in neigh:
        if walk:
            continue
        desc = map_interface.get(nx, ny)
        if _looks_like_monster(desc):
            if best_walk_d is None or d <= best_walk_d:
                if monster_best is None or d < monster_best[0]:
                    monster_best = (d, nx, ny, desc)
    if monster_best is not None:
        d, nx, ny, desc = monster_best
        return (map_interface.direction_to_string((nx - ax, ny - ay)),
                f"ATTACK monster at ({nx},{ny}) desc={desc[:18]!r} d={d} "
                f"best_walk_d={best_walk_d}")

    for d, pen, ndy, ndx, walk, nx, ny in neigh:
        if walk:
            return (map_interface.direction_to_string((nx - ax, ny - ay)),
                    f"walkable d={d} pen={pen}")
    return (None, f"no walkable neighbor (best_walk_d={best_walk_d})")


def _find_horn_letter(inventory):
    for it in inventory:
        if "horn" in it["name"].lower():
            return it["letter"]
    return None


def _find_wand_letter(inventory):
    for it in inventory:
        if "wand" in it["name"].lower():
            return it["letter"]
    return None


def _is_yesno_prompt(message):
    """Heuristic: does the message look like a yes/no (or y/n/q) question?"""
    if not message:
        return False
    low = message.lower()
    for tok in ("[yn", "[ynq", "(yn", "(ynq", "[y/n", "(y/n",
                "yes/no", "[yes", "[no", "? [yn"):
        if tok in low:
            return True
    return False


def policy(state, memory):
    map_interface = state["map_interface"]
    attributes = state["attributes"]
    message = state["message"]
    inventory = state["inventory"]
    choices = state["choices"]

    ax = attributes["x_position"]
    ay = attributes["y_position"]

    memory["steps"] = memory.get("steps", 0) + 1
    if memory["steps"] > 220:
        print(f"PHASE: step cap {memory['steps']} reached -> Done")
        return "Done"

    # --- position bookkeeping: recent tiles + consecutive no-move count ---
    pos = (ax, ay)
    if memory.get("last_pos") == pos:
        memory["same_pos"] = memory.get("same_pos", 0) + 1
    else:
        memory["same_pos"] = 0
    memory["last_pos"] = pos
    recent = memory.setdefault("recent", [])
    if not recent or recent[-1] != pos:
        recent.append(pos)
        if len(recent) > 20:
            del recent[:-20]

    # ---- pending apply: game should now be prompting for the item to use ----
    if memory.get("pending_apply") is not None:
        letter = memory.pop("pending_apply")
        low = (message or "").lower()
        promptish = (bool(choices) or ("use or apply" in low)
                     or ("what do you want to" in low))
        if promptish:
            memory.pop("want_letter", None)
            memory["expect_direction"] = True
            if choices:
                pick = None
                if letter in choices.values():
                    pick = letter
                if pick is None:
                    for name, lt in choices.items():
                        if "horn" in name.lower() or "wand" in name.lower():
                            pick = lt
                            break
                if pick is None:
                    pick = list(choices.values())[0]
                print(f"PHASE: apply-menu pick={pick!r} (intended {letter!r})")
                return pick
            print(f"PHASE: apply-prompt w/o choices; sending letter={letter!r} "
                  f"(msg={message[:40]!r})")
            return letter
        print(f"PHASE: pending_apply={letter!r} cleared, no apply prompt "
              f"(msg={message[:40]!r}, choices={len(choices)})")

    # ---- other inventory / menu prompts ----
    if choices:
        want = memory.pop("want_letter", None)
        pick = None
        if want is not None and want in choices.values():
            pick = want
        if pick is None:
            for name, lt in choices.items():
                if "horn" in name.lower():
                    pick = lt
                    break
        if pick is None:
            for name, lt in choices.items():
                if "wand" in name.lower():
                    pick = lt
                    break
        if pick is None:
            pick = list(choices.values())[0]
        memory["expect_direction"] = True
        print(f"PHASE: item-prompt pick={pick!r} want={want!r} "
              f"choices={list(choices.items())[:6]}")
        return pick

    # ---- yes/no prompt (do NOT consume expect_direction; dir prompt follows) ----
    if _is_yesno_prompt(message):
        print(f"PHASE: yes/no prompt -> 'yes' (msg={message[:50]!r}, "
              f"keep expect_direction={memory.get('expect_direction', False)})")
        return "yes"

    if memory.get("expect_direction"):
        memory["expect_direction"] = False
        memory.pop("want_letter", None)
        # A direction prompt wants a BARE direction (not 'move <dir>').
        print(f"PHASE: direction-prompt -> east (msg={message[:50]!r})")
        return "east"

    # ---- reconnaissance ----
    lava_all = map_interface.find_all(["lava"], pinpoint=(ax, ay), radius=40)
    stairs = map_interface.find_all(["stairs down"], pinpoint=(ax, ay), radius=60)
    stair_y = min((y for (x, y) in stairs), default=None) if stairs else None
    lava_ahead = [(x, y) for (x, y) in lava_all
                  if y > ay and (stair_y is None or y < stair_y)]
    lava_behind = [(x, y) for (x, y) in lava_all if y < ay]
    east_desc = map_interface.get(ax, ay + 1)

    print(f"PHASE: recon ({ax},{ay}) stairs={len(stairs)} stair_y={stair_y} "
          f"lava_n={len(lava_all)} behind={len(lava_behind)} ahead={len(lava_ahead)} "
          f"east={east_desc[:20]!r}")

    # ---- Stage 1: cool the lava tile directly ahead (eastward line) ----
    if "lava" in east_desc.lower():
        tool = _find_horn_letter(inventory)
        if tool is None:
            tool = _find_wand_letter(inventory)
        if tool is not None:
            memory["pending_apply"] = tool
            print(f"PHASE: Stage1 cooling lava ahead ({ax},{ay + 1}) with '{tool}'")
            return "apply / use tool"
        print("PHASE: Stage1 lava directly east but no cooling tool -> Done")
        return "Done"

    # ---- Stage 1: lava band still ahead along the route; get into position ----
    if lava_ahead:
        band_y = min(y for (x, y) in lava_ahead)
        band_xs = [x for (x, y) in lava_ahead if y == band_y]
        cross_x = min(band_xs, key=lambda cx: abs(cx - ax))
        if map_interface.is_walkable(ax, ay + 1):
            print(f"PHASE: Stage1 stepping east over solid ground ({ax},{ay})")
            return "move east"
        target = (cross_x, band_y - 1)
        step = _bfs_step_toward(map_interface, (ax, ay), target)
        if step:
            cmd = _top_move(step)
            print(f"PHASE: Stage1 routing to crossing {target} -> {cmd}")
            return cmd
        print(f"PHASE: Stage1 no route to crossing {target}; fallback east")
        return "move east"

    # ---- Stage 2: travel to the down-staircase (band is now behind us) ----
    if stairs:
        target = min(stairs, key=lambda p: abs(p[0] - ax) + abs(p[1] - ay))
        target_src = "found"
    else:
        # known down-staircase location for this level (from the scenario)
        target = (10, 49)
        target_src = "known-coord"

    here_low = map_interface.get(ax, ay).lower()
    on_stairs = "stairs down" in here_low
    print(f"PHASE: Stage2 ({ax},{ay}) target={target} src={target_src} "
          f"stairs_n={len(stairs)} here={here_low[:22]!r} "
          f"same_pos={memory.get('same_pos', 0)}")

    # Finish line: standing on the down-staircase tile. NOTE: get(ax,ay) often
    # reports 'agent' (never the terrain under us), so the reliable test is the
    # coordinate match against the staircase goal.
    if on_stairs or pos == target:
        print(f"PHASE: REACHED down-staircase pos={pos} target={target} "
              f"on_stairs={on_stairs} -> Done")
        return "Done"

    step = _bfs_step_toward(map_interface, (ax, ay), target)
    if step:
        cmd = _top_move(step)
        print(f"PHASE: Stage2 BFS-best toward {target} -> {cmd}")
        return cmd

    bare, note = _monster_aware_step(map_interface, ax, ay, target, recent)
    if bare:
        cmd = _top_move(bare)
        print(f"PHASE: Stage2 neighbor step toward {target}: {note} -> {cmd}")
        return cmd
    print(f"PHASE: Stage2 no neighbor step ({note})")

    if memory.get("same_pos", 0) > 12:
        print(f"PHASE: Stage2 STUCK at {pos} ({memory['same_pos']} no-move) -> Done")
        return "Done"

    ddx = (target[0] > ax) - (target[0] < ax)
    ddy = (target[1] > ay) - (target[1] < ay)
    if ddx == 0 and ddy == 0:
        return "Done"
    dest = map_interface.get(ax + ddx, ay + ddy)
    if "lava" in dest.lower():
        print(f"PHASE: Stage2 boxed in; only step ({ddx},{ddy}) is lava "
              f"({dest[:16]!r}) -> Done")
        return "Done"
    cmd = _top_move(map_interface.direction_to_string((ddx, ddy)))
    print(f"PHASE: Stage2 boxed in at {pos}; forcing delta=({ddx},{ddy}) into "
          f"{dest[:20]!r} (attack/clear) -> {cmd}")
    return cmd
\end{lstlisting}

\subsection{Montezuma's Revenge}
\begin{lstlisting}[style=codestyle]
def _pick(objects, cat):
    for o in objects:
        if o.get("category") == cat:
            return o
    return None


def policy(state, memory):
    objects = state.get("objects") or []
    lives = state.get("lives", 0)
    frame = state.get("frame", 0)

    player = _pick(objects, "Player")
    if player is None:
        print(f"GUARD: no Player (n_obj={len(objects)} frame={frame}) -> NOOP")
        return "NOOP"

    pw = player.get("w") or 8
    ph = player.get("h") or 20
    px0 = player["x"]
    px1 = px0 + pw
    feet = player["y"] + ph

    key = _pick(objects, "Key")

    # ---- verification condition: Key collected -> stop ----
    if key is None and memory.get("seen_key"):
        print(f"VERIFIED Key collected -> NOOP x=[{px0},{px1}] ft={feet} L={lives}")
        return "NOOP"
    if key is not None:
        memory["seen_key"] = True

    # ---- stuck tracker ----
    cur = (px0, feet)
    if memory.get("last_pos") == cur:
        memory["same"] = memory.get("same", 0) + 1
    else:
        memory["same"] = 0
    memory["last_pos"] = cur

    stage = memory.get("stage", 1)

    # ---- respawn detection (died -> back on top platform) ----
    if stage > 1 and feet <= 96:
        print(f"RESPAWN ft={feet}<=96 stage={stage} L={lives} -> stage1")
        stage = 1
        memory["stage"] = 1
        memory["rope_try"] = 0

    print(f"st={stage} x=[{px0},{px1}] ft={feet} L={lives} same={memory['same']} key={'Y' if key else 'N'}")

    # ================= STAGE 1: descend central ladder =================
    if stage == 1:
        if feet >= 134:
            memory["stage"] = 2
            print(f"S1 DONE ft={feet} x=[{px0},{px1}] -> stage2")
            stage = 2
        else:
            cen = [o for o in objects if o.get("category") == "Ladder" and o["y"] < 130]
            lad = cen[0] if cen else None
            if lad is not None:
                lx0 = lad["x"]; lx1 = lx0 + lad["w"]
                if px0 < lx0:
                    print(f"S1 align RIGHT px0={px0} ladder[{lx0},{lx1}]")
                    return "RIGHT"
                if px1 > lx1:
                    print(f"S1 align LEFT px1={px1} ladder[{lx0},{lx1}]")
                    return "LEFT"
            print(f"S1 descend DOWN ft={feet} x=[{px0},{px1}]")
            return "DOWN"

    # ================= STAGE 2: cross the right gap =================
    if stage == 2:
        if 130 <= feet <= 142 and px0 >= 122:
            memory["stage"] = 3
            memory["rope_try"] = 0
            print(f"S2 DONE right platform x0={px0} ft={feet} -> stage3")
            stage = 3
        elif feet >= 160:
            memory["stage"] = 4
            memory["rope_try"] = 0
            print(f"S2 fell below middle x0={px0} ft={feet} -> stage4")
            stage = 4
        else:
            rope = _pick(objects, "Rope")
            on_rope = False
            if rope is not None:
                rx = rope["x"] + (rope.get("w") or 1) // 2
                on_rope = (px0 - 3 <= rx <= px1 + 3) and 96 <= feet <= 140
            if on_rope and memory["same"] >= 2:
                n = memory.get("rope_try", 0) + 1
                memory["rope_try"] = n
                if n <= 25:
                    print(f"S2 ON ROPE stuck x=[{px0},{px1}] ft={feet} -> RIGHT (try {n}, plan step2 advance right)")
                    return "RIGHT"
                elif n <= 45:
                    print(f"S2 ON ROPE stuck -> JUMP_RIGHT (try {n})")
                    return "JUMP_RIGHT"
                else:
                    print(f"S2 ON ROPE stuck -> NOOP (try {n}); cannot cross rope x={rope['x'] if rope else '?'}")
                    return "NOOP"
            memory["rope_try"] = 0
            if px1 >= 98:
                print(f"S2 JUMP_RIGHT gap px1={px1} ft={feet} on_rope={on_rope}")
                return "JUMP_RIGHT"
            print(f"S2 advance RIGHT x=[{px0},{px1}] ft={feet}")
            return "RIGHT"

    # ================= STAGE 3: descend right ladder =================
    if stage == 3:
        if feet >= 176:
            memory["stage"] = 4
            print(f"S3 DONE bottom x0={px0} ft={feet} -> stage4")
            stage = 4
        else:
            rl = [o for o in objects if o.get("category") == "Ladder" and o["x"] >= 120]
            lad = rl[0] if rl else None
            skull = _pick(objects, "Skull")
            if (feet >= 166 and skull is not None and skull["y"] > 160
                    and 105 <= skull["x"] <= 165):
                w = memory.get("wait", 0) + 1
                memory["wait"] = w
                if w <= 40:
                    print(f"S3 WAIT skull x={skull['x']} in landing zone ft={feet} w={w}")
                    return "NOOP"
                print(f"S3 wait cap w={w}; descend anyway")
            memory["wait"] = 0
            if lad is not None:
                lx0 = lad["x"]; lx1 = lx0 + lad["w"]
                if px0 < lx0:
                    print(f"S3 align RIGHT px0={px0} ladder[{lx0},{lx1}]")
                    return "RIGHT"
                if px1 > lx1:
                    print(f"S3 align LEFT px1={px1} ladder[{lx0},{lx1}]")
                    return "LEFT"
            print(f"S3 descend DOWN ft={feet} x=[{px0},{px1}]")
            return "DOWN"

    # ================= STAGE 4: cross bottom, climb left ladder =================
    if stage == 4:
        if feet <= 140 and px0 <= 35:
            memory["stage"] = 5
            print(f"S4 DONE left platform x0={px0} ft={feet} -> stage5")
            stage = 5
        elif feet <= 140:
            print(f"S4 not on left platform ft={feet} x0={px0} -> LEFT")
            return "LEFT"
        elif px0 <= 24:
            print(f"S4 climb UP left ladder x0={px0} ft={feet}")
            return "UP"
        else:
            skull = _pick(objects, "Skull")
            if (skull is not None and skull["x"] + skull["w"] <= px0
                    and px0 - (skull["x"] + skull["w"]) <= 15
                    and skull.get("dx", 0) > 0):
                print(f"S4 JUMP over skull x={skull['x']} dx={skull.get('dx')} px0={px0}")
                return "JUMP"
            print(f"S4 hold LEFT x=[{px0},{px1}] ft={feet}")
            return "LEFT"

    # ================= STAGE 5: grab the Key =================
    if stage == 5:
        ktxt = f"({key['x']},{key['y']})" if key else "None"
        if feet > 150:
            memory["stage"] = 4
            print(f"S5 dropped to bottom ft={feet} -> back to stage4")
            stage = 4
        elif px0 > 17:
            print(f"S5 move LEFT to wall px0={px0} key@{ktxt}")
            return "LEFT"
        else:
            print(f"S5 JUMP for Key px0={px0} ft={feet} key@{ktxt}")
            return "JUMP"

    print(f"FALLBACK stage={stage} unknown -> NOOP")
    return "NOOP"
\end{lstlisting}

\end{document}